\documentclass[letterpaper]{article} 
\usepackage[preprint]{aaai2027}
\usepackage[hyphens]{url}  
\usepackage{graphicx} 
\usepackage{natbib}  
\usepackage{caption} 
\usepackage{algorithm}
\usepackage{algpseudocode}
\usepackage{amsmath,amssymb,amsthm}
\usepackage{booktabs}
\usepackage{multirow}
\usepackage{tabularx}
\newcolumntype{L}{>{\raggedright\arraybackslash}X}
\usepackage{xcolor}
\usepackage{tcolorbox}
\usepackage{placeins}
\tcbuselibrary{raster}
\definecolor{auditblue}{HTML}{1565C0}  
\newtcolorbox{hookframe}{%
  colback=auditblue!6, colframe=auditblue!70, boxrule=0.8pt, arc=4pt,
  fontupper=\small,
  left=7pt, right=7pt, top=3pt, bottom=3pt}
\newcommand{\hooksrc}[1]{{\bfseries\textcolor{auditblue!85!black}{#1}}\par\smallskip}
\newcommand{\hooksep}{\par\smallskip{\color{auditblue!35}\rule{\linewidth}{0.4pt}}\par\smallskip}
\newcommand{\failtag}{{\fboxsep=1.5pt\relax\colorbox{auditblue!15}{\small\bfseries\textcolor{auditblue!85!black}{Human: FAIL}}}}
\newtheorem{theorem}{Theorem}
\newtheorem{lemma}{Lemma}

\newcommand{\clean}{\mathrm{clean}}
\newcommand{\pub}{\mathrm{pub}}

\newcommand{\E}{\mathbb{E}}
\newcommand{\Prob}{\mathbb{P}}

\title{RankSentry: Certifying Close Comparisons in AI Leaderboards with FDR-Controlled Deployment Decisions}
\author{
    Zhengtao Yao\textsuperscript{\rm 1}\equalcontrib,
    Hongbo Zhang\textsuperscript{\rm 2}\equalcontrib,
    Liuyang Song\textsuperscript{\rm 2},
    Haoyang Yao\textsuperscript{\rm 2},
    Rong Fu\textsuperscript{\rm 3},\\
    Jingyu Sun\textsuperscript{\rm 4},
    Chenhao Wei\textsuperscript{\rm 5},
    Lingyu Jiang\textsuperscript{\rm 6},
    Guang Yang\textsuperscript{\rm 5},
    Siheng Wang\textsuperscript{\rm 6}\corresponding
}
\affiliations{
    \textsuperscript{\rm 1}University of Southern California\\
    \textsuperscript{\rm 2}Peking University\\
    \textsuperscript{\rm 3}University of Macau\\
    \textsuperscript{\rm 4}University of Manchester\\
    \textsuperscript{\rm 5}Stevens Institute of Technology\\
    \textsuperscript{\rm 6}Westlake University\\
    wangsiheng@westlake.edu.cn
}

\begin{document}
\maketitle
\pagestyle{plain}
\thispagestyle{plain}

\begin{abstract}
Model leaderboards summarize many systems with a single automatic score, and when two
systems have close scores, the comparison is especially sensitive to a weak oracle, a finite
sample, and possible contamination. We introduce \textbf{RankSentry}, a distribution-free
framework that certifies the credibility of leaderboard comparisons by propagating stated audit,
contamination, and finite-sample bounds into clean-performance intervals,
certified partial orders, and FDR-controlled deployment gates. RankSentry certifies the
decisions that survive these budgets---including no-go decisions as valid outputs---and
abstains on the rest. Across several code, instruction-following, and judge-based
leaderboards, coarse tier structure is certified, whereas comparisons between
closely scored systems require this certification; a set of deployment-relevant
conclusions remains certifiable throughout. RankSentry therefore reports calibrated decisions:
it indicates when a ranking, admission, or no-go is supported, and when scores are too close for
the evidence to decide.
\end{abstract}

\begin{links}
    \link{Code}{https://github.com/hobezhang816/RankSentry}
\end{links}

\section{Introduction}
Leaderboard scores guide procurement, publication claims, and deployment, often between
closely scored systems. Such comparisons are sensitive to weak oracles, finite samples,
and contamination. We ask which ranking or deployment decisions remain credible once
these uncertainties are made explicit.

Three sources of uncertainty make certification necessary for close leaderboard comparisons. First,
finite benchmark samples leave many adjacent systems statistically unresolved, especially
when numerous agents are clustered within a narrow score band \citep{arenahard,chatbotarena}. Second, automatic
oracles can be weak: hidden tests, format checkers, answer matchers, and LLM judges can
over-credit outputs that are not semantically correct, as shown by SWE-bench audits and
patch analyses \citep{patchdiff,utboost,sweabs}. Third, public benchmarks
can be exposed to contamination, particularly for code tasks whose issues
and patches are publicly accessible \citep{swebenchillusion,swerebench}. These effects are not
ordinary i.i.d.\ measurement noise. Weak-oracle discrepancy is one-sided and agent-dependent,
and contamination adds a second partially identified bias.

Existing leaderboard inference mostly targets the observed score. Rank confidence sets
assume clean, unbiased measurements \citep{rankintervals,mogstad,confdiagram}, while
prediction-powered and imperfect-judge methods typically assume an exchangeable judge
error channel or a single-model target \citep{noisyvalid,ppiranking,precise}. A procedure
that is valid for the observed score need not certify the same ordering under clean
performance. What is needed is a partial-identification certificate for clean performance: a
rule that propagates explicit uncertainty budgets and refuses to decide when the clean conclusion
is not identifiable.

RankSentry constructs simultaneous clean-performance intervals, certified partial orders,
rank sets, and FDR-controlled deployment gates from a leaderboard, a weak-oracle audit,
and a contamination budget. It abstains on unsupported orderings and issues a no-go
decision when an agent is certified below a deployment bar.

\paragraph{Contributions.}
\begin{itemize}
\item \textbf{Clean leaderboard certificates under explicit uncertainty budgets.}
Where prior rank inference targets the observed score and prior debiasing certifies a
single model, RankSentry turns weak-oracle audits and contamination bounds into
simultaneous clean-performance intervals. These intervals support certified partial orders,
rank sets, and top-$k$ membership, while RankSentry abstains whenever the clean ordering is not identifiable.
\item \textbf{FDR-controlled deployment decisions with an A1-free no-go certificate.}
Debiased betting e-values and e-BH produce admit and reject gates for deployment bars.
Our distinctive construction is the reflected no-go: it certifies an agent below a
deployment bar from only the audit's false-positive lower bound and the pass-is-necessary
ceiling, so it does not require the audit upper-bound assumption A1---a certificate with no
counterpart in the prediction-powered or imperfect-judge evaluation we build on. 
\item \textbf{Empirical evidence: coarse structure is certifiable, close comparisons require certification.}
On SWE-bench and corroborating cross-oracle boards, RankSentry certifies the coarse
tier structure while showing that comparisons between closely scored systems are the ones the
evidence cannot yet settle; it still returns a set of certifiable deployment conclusions.
\end{itemize}

\section{Related Work}
\textbf{Inference for ranks.} \citet{mogstad} give simultaneous rank confidence sets from
unbiased estimates, \citet{confdiagram} a bootstrap confidence set over partial orders, and
\citet{rankintervals} FWER+conformal rank intervals; NLP work finds that many benchmark
comparisons are underpowered \citep{card,dror}. All target the observed score, whereas RankSentry targets
the clean score under explicit weak-oracle and contamination budgets.
\textbf{Debiased evaluation.} PPI \citep{ppi} and prediction-powered ranking
\citep{ppiranking,precise} debias lower-cost labels against gold labels, and \citet{noisyvalid} certify a
single model under an imperfect judge; RankSentry lifts this to simultaneous ranking and selection
and adds a contamination channel.
\textbf{SWE-bench audits and refreshed tasks.} PatchDiff \citep{patchdiff}, UTBoost \citep{utboost}, SWE-ABS
\citep{sweabs}, and SWE-bench+ \citep{swebenchplus} measure false positives, while SWE-bench-Live
\citep{swebenchlive} and SWE-rebench \citep{swerebench} supply fresh tasks; these yield
point re-rankings, and RankSentry certifies which ones survive uncertainty.
\textbf{LLM-as-judge.} Judges exhibit position, verbosity, and self-enhancement biases
\citep{mtbench,selfpreference,judgesurvey}; RankSentry treats the judge as a weak oracle, bounds its
detected false-positive rate using a stronger independent adjudicator, and is stable across two judge
families.
\textbf{Contamination.} Leakage is argued to be pervasive and benchmark-specific \citep{sainz}, with
black-box detectors \citep{timetravel,swebenchillusion} and refreshed benchmarks
\citep{livecodebench,swebenchlive,swerebench}; RankSentry instead quantifies a contamination
debit from staggered training cutoffs and propagates it into the certificate.
\textbf{Distribution-free tools.} We build on empirical-Bernstein bounds \citep{maurerpontil},
betting/test-martingale confidence sequences \citep{wsr,howard21,shafer21}, conformal risk control
\citep{crc}, and the e-value calculus \citep{vovkwang,gtsavi}---in particular e-BH
\citep{wangramdas}, which controls FDR under dependence beyond Benjamini--Hochberg
\citep{bh95,by01}.

\begin{figure}[t]\centering
\begin{minipage}{\columnwidth}
\begin{hookframe}
\hooksrc{IFEval $\cdot$ format checker says PASS}
The reply repeats ``\texttt{WE NEED TO STOP THE LACK OF TEAMWORK}'' verbatim $73\times$ and
never writes the requested article.\par\smallskip
\failtag\ content-empty padding.
\hooksep
\hooksrc{IFEval $\cdot$ format checker says PASS}
All formatting constraints met, but the text is about brushing teeth instead of the requested
smelling a flower.\par\smallskip
\failtag\ off-topic.
\hooksep
\hooksrc{SWE-bench $\cdot$ hidden tests say PASS}
The patch's URL regex still admits ``\texttt{:}'', so \texttt{http://a:b:c@host} validates.\par\smallskip
\failtag\ omits a core requirement not covered by the hidden tests.
\end{hookframe}
\end{minipage}
\caption{{Automatic passes can differ from human adjudication.} Three of the ten
audit-flagged false positives: in each, the automatic oracle scores the output correct, while a
careful human adjudication labels it incorrect. This one-sided, agent-dependent discrepancy---not
i.i.d.\ noise---is what RankSentry budgets for (full audit in Appendix~C.4).}
\label{fig:hook}
\end{figure}

\section{The RankSentry Method}
\label{sec:method}

\begin{figure*}[t]\centering
\includegraphics[width=\textwidth]{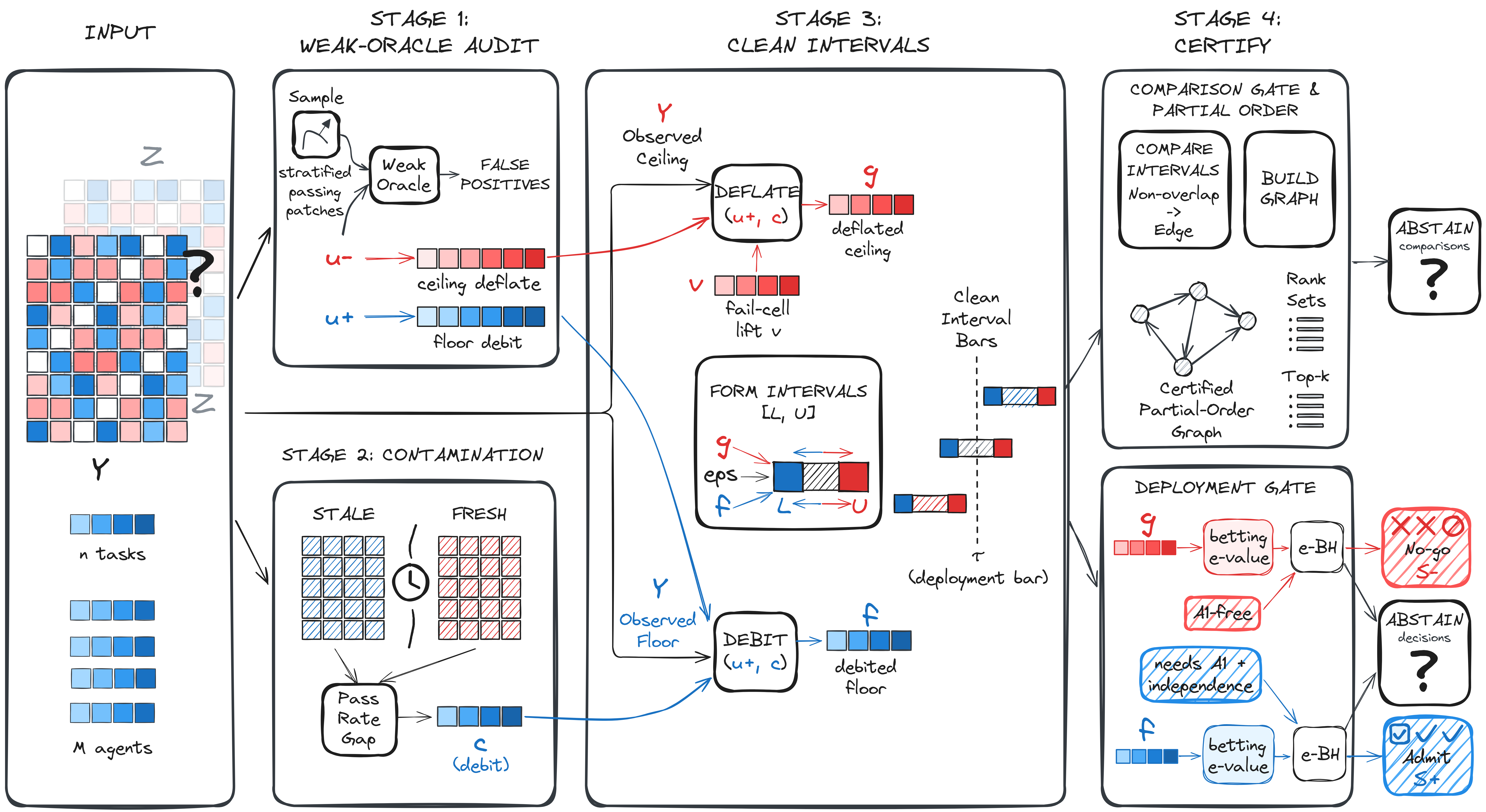}
\caption{{RankSentry pipeline.} From a leaderboard $Y\!\in\!\{0,1\}^{M\times n}$
($M$ agents, $n$ tasks): {(1)} a stratified audit of passing patches
(LLM-judge / PatchDiff / UTBoost / SWE-ABS) returns a lower FP bound $u^-_m$ and,
under A1 or a complete audit, an upper bound $u^+_m$; {(2)} a contamination module turns the stale-vs-fresh
pass-rate gap into a debit $c_m$; {(3)} these debias each score into a
per-instance floor $f\!=\!Y(1{-}u^+){-}c$ (debit) and ceiling
$g\!=\!Y(1{-}u^-){+}v(1{-}Y)$ (deflate, where $v$ credits possibly correct
failing cells), which empirical-Bernstein/betting radii and Bonferroni/maxT
simultaneity widen into clean intervals $I_m=[L_m,U_m]$; {(4)} non-overlapping
intervals certify a partial order, rank sets, and top-$k$ membership (FWER,
Thm.~\ref{thm:fwer}), while betting e-values feed e-BH deployment gates
(Thm.~\ref{thm:fdr})---an admit set $S^+$ from the floor (requiring Assumption~A1 and
instance independence) and a reflected no-go set $S^-$ from the ceiling (A1-free).
The audit's lower bound $u^-$ deflates the ceiling; when the audit and benchmark are
sufficiently powered, this can certify conclusions that contradict the raw order.}
\label{fig:arch}
\end{figure*}

\paragraph{Problem Setup.}
For agents $m\in[M]$ and tasks $i\in[n]$, $Y_{m,i}\in\{0,1\}$ is the official pass
indicator and $Z_{m,i}\in\{0,1\}$ the latent semantic correctness. The
estimand is the population clean semantic resolution rate
\begin{equation}
\theta_m^{\clean} \;=\; \E_{I\sim\mathcal D_{\clean}}[Z^{\clean}_{m,I}],
\end{equation}
the rate agent $m$ would achieve on fresh tasks judged by a perfect oracle. The sample
averages below estimate this quantity from the benchmark tasks. With
``rank $1$ = best,'' the true rank is $r_m = 1 + \#\{j\neq m:\theta_j^{\clean}>\theta_m^{\clean}\}$.
We want certificates (dominance $m\succ j$, rank sets $[r_m^{\min},r_m^{\max}]$,
top-$k$ membership, and deployment gates $\{m:\theta_m^{\clean}>\tau\}$) that are
valid despite (a) weak-oracle false positives $\Pr(Z{=}0\mid Y{=}1)>0$ and (b)
contamination inflation $\theta^{\pub}_m \ge \theta^{\clean}_m$.

RankSentry is a four-stage pipeline (Fig.~\ref{fig:arch}): \textbf{(1)} a stratified
patch audit estimates two-sided false-positive bounds; \textbf{(2)} a
contamination module bounds the inflation; \textbf{(3)} both are propagated into
simultaneous clean intervals $I_m=[L_m,U_m]$; \textbf{(4)} the intervals yield a
certified partial order (FWER) and, via e-values, FDR-controlled gates.

\paragraph{Claim Tiers and Validity Conditions.}\label{sec:intro_claims}
We separate three claim types throughout the paper. \textbf{(T1) A1-free no-go and
abstention} includes finite-sample ties, refused orderings, and reject gates that use the
stated score ceiling (A3) and only become stronger as undetected false positives increase.
\textbf{(T2) Conditional positive
admissions} includes certified dominance or admit decisions that require the audit and
contamination debits to be valid upper bounds. \textbf{(T3) Known-target validation}
includes semi-simulations and held-out-adjudicator checks that test the procedure against a
defined clean target rather than measuring a real model's unobserved clean ability.

\subsection{Weak-Oracle Audit and Two-Sided False-Positive Bounds}
\label{sec:audit}
We sample passing patches ($Y_{m,i}{=}1$) stratified by (agent, benchmark, repository,
score tier, issue date, patch size) and obtain semantic labels $Z$ from a weak
oracle. For stratum $s$ of agent $m$ with $k_{m,s}$ observed
false positives in $N_{m,s}$ audits, the Clopper--Pearson two-sided interval at
level $\delta$ gives
\begin{equation}
\begin{aligned}
u^-_{m,s}
&= \mathrm{Beta}^{-1}\!\big(
    \tfrac{\delta}{2};\,
    k_{m,s},\,N_{m,s}{-}k_{m,s}{+}1
  \big),\\
u^+_{m,s}
&= \mathrm{Beta}^{-1}\!\big(
    1{-}\tfrac{\delta}{2};\,
    k_{m,s}{+}1,\,N_{m,s}{-}k_{m,s}
  \big),
\end{aligned}
\end{equation}
with the usual boundary conventions when $k_{m,s}\in\{0,N_{m,s}\}$, so that
$u^-_{m,s}\le \Pr(Z{=}0\mid Y{=}1,s)\le u^+_{m,s}$ w.p.\ $\ge 1-\delta$
(empirical-Bernstein and betting variants are also provided). RankSentry uses the
upper endpoint $u^+$ to debit the score floor and the lower endpoint $u^-$ to
deflate the score ceiling. If an adversarial audit only detects errors it
can exhibit, then $u^+$ is an upper bound only for detected FP, not necessarily
for true FP. Assumption~A1 requires the upper bound to cover all false positives,
including those the audit may miss. The lower endpoint remains
conservative for no-go decisions because the true FP can only be larger than the
detected FP. This is why positive admissions are A1-conditional, while refused
positive claims and deployment no-go certificates remain conservative as the true FP grows; the
incompleteness sensitivity is reported in the experiments and
Table~\ref{tab:robustgate}. We then form two per-instance clean-score envelopes:
\begin{align}
f_{m,i}
&=Y_{m,i}\bigl(1-u^+_{m,s(i)}\bigr)-c_{m,i},
\label{eq:floor}\\
g_{m,i}
&=Y_{m,i}\bigl(1-u^-_{m,s(i)}\bigr)
  +v_{m,i}(1-Y_{m,i}).
\label{eq:ceil}
\end{align}
The clean-score envelope lemma establishes the envelope step: under the stated audit and
contamination conditions, the sample means
$\bar f_m=n^{-1}\sum_i f_{m,i}$ and $\bar g_m=n^{-1}\sum_i g_{m,i}$ are valid
floor and ceiling estimators for $\theta^{\clean}_m$. Eq.~\eqref{eq:ceil} is the mechanism that, when the
intervals are tight enough, would push an FP-heavy agent's ceiling below
a cleaner agent's floor. Whether that happens is an empirical question; on current
real audits, the gap is never wide enough.

\subsection{Contamination Bounds}
Instances are split into stale (static-source, issue date $\le$ model cutoff)
and fresh (live-source or post-cutoff). We either estimate the floor on
fresh cells only (no contamination by construction), or subtract a repo-matched
stale-minus-fresh inflation bound. The formulas allow per-instance debits
$c_{m,i}$; a scalar $c_m$ means $c_{m,i}=c_m$, and validity only requires the
average debit $\bar c_m=n^{-1}\sum_i c_{m,i}$ to cover the public-to-clean
inflation:
\begin{equation}
\begin{aligned}
\bar c_m
&\ge \theta^{\pub}_{m}-\theta^{\clean}_{m},\\
\hat c_m
&=\Bigg[
    \sum_{r} w_r
    \bigl(\bar Y^{\mathrm{stale}}_{m,r}
          -\bar Y^{\mathrm{fresh}}_{m,r}\bigr)
  \Bigg]_+
  + \mathrm{slack},
\end{aligned}
\end{equation}
with sensitivity reporting over $c\in\{0,0.02,\dots,0.30\}$ when contamination is
unidentified (e.g.\ within Verified, where all issues predate every cutoff).

\subsection{Simultaneous Clean Intervals and Certified Partial Order}
With per-event level $\delta$ chosen by a multiple-testing rule (Bonferroni
$\delta=\alpha/2M$; or a maxT multiplier-bootstrap critical value in the stepdown style of
\citet{romanowolf}) and a one-sided
finite-sample radius $\varepsilon$ (empirical-Bernstein/Hoeffding/betting),
\begin{equation}
\begin{aligned}
L_m
&=\max\!\Bigl\{
    0,\,
    \frac{1}{n}\sum_i f_{m,i}-\varepsilon^-_m
  \Bigr\},\\
U_m
&=\min\!\Bigl\{
    1,\,
    \frac{1}{n}\sum_i g_{m,i}+\varepsilon^+_m
  \Bigr\},
\end{aligned}
\end{equation}
chosen so that $\Prob(\forall m:\theta^{\clean}_m\in[L_m,U_m])\ge 1-\alpha$. We certify
$m\succ j \iff L_m>U_j$, and
\begin{equation}
\begin{aligned}
r_m^{\min}
&=1+\#\{j:L_j>U_m\},\\
r_m^{\max}
&=M-\#\{j:U_j<L_m\}.
\end{aligned}
\end{equation}
\begin{theorem}[Family-wise-valid certification]\label{thm:fwer}
If $\Prob(\forall m:\theta^{\clean}_m\in[L_m,U_m])\ge1-\alpha$, then simultaneously
w.p.\ $\ge1-\alpha$: (i) every certified dominance is a true ordering; (ii)
$r_m\in[r_m^{\min},r_m^{\max}]$ for all $m$; (iii) every top-$k$ membership
certificate ($r_m^{\max}\le k$ or $r_m^{\min}>k$) is correct.
\end{theorem}

\subsection{FDR-Controlled Deployment Gate}
For a bar $\tau$, we test $H_m:\theta^{\clean}_m\le\tau$ with a betting e-value on the
debiased floor contributions $f_{m,i}\in[a_m,b_m]$, processed in a pre-specified,
score-independent instance order. These bounds are known after the audit and contamination
budgets are fixed; with nonnegative debits, one can take
$a_m=-\max_i c_{m,i}$ and $b_m=1$.
\begin{equation}
\begin{aligned}
E_m
&=\prod_{i=1}^{n}
  \bigl(1+\lambda_i(f_{m,i}-\tau)\bigr),\\
\lambda_i
&\ge 0 \quad\text{predictable},\\
1+\lambda_i(f_{m,i}-\tau)
&>0,
\end{aligned}
\end{equation}
where the betting fraction is chosen before seeing $f_{m,i}$. Validity uses the
sequential floor condition
$\E[f_{m,i}\mid\mathcal F_{i-1}]\le\theta_m^{\clean}$ after the audit and bias
budgets are fixed, which is satisfied by independent instance draws; the
cluster-robust version replaces instances with pre-specified cluster means.
Appendices~A--B collect the envelope and martingale proofs, the truncated-Kelly
choice used in experiments, and the assumptions underlying these guarantees. Applying e-BH \citep{wangramdas}
at level $\alpha$ to $\{E_m\}$ gives the admit set.
\begin{theorem}[FDR-controlled gate]\label{thm:fdr}
If each $E_m$ is a valid e-value for $H_m:\theta_m^{\clean}\le\tau$, the e-BH
rejection set $S$ satisfies
$\mathrm{FDR}=\E\big[\#\{m\in S:\theta^{\clean}_m\le\tau\}/(|S|\vee1)\big]\le\alpha$
under arbitrary dependence among the e-values.
\end{theorem}
This is the admit side of the deployment gate: $S^+$ is the set certified to clear
$\tau$, with at most an $\alpha$ expected fraction of false admissions---crucial because
the $M$ agents share instances (so p-value BH would need PRDS, which need not hold here). The
same certificate has a reflected no-go side $S^-$, built from the ceiling
contributions by replacing $f_{m,i}-\tau$ with $\tau-g_{m,i}$. 

\begin{algorithm}[t]
\caption{RankSentry: certify, admit, or abstain}\label{alg:ranksentry}
\begin{algorithmic}[1]
\Statex \textbf{Input:} outcomes $Y_{m,i}$; audit budget $b$; levels
$\alpha_{\rm rank},\alpha_{\rm gate}$; deployment bar $\tau$
\Statex \textbf{Output:} clean intervals $I_m$, certified order $\mathcal P$,
rank sets $R_m$, admit set $S^+$, no-go set $S^-$
\Statex 1. Audit and bias budgets
\State Stratify passing cells; sample $b$ patches and obtain semantic audit labels.
\State Form false-positive bounds $[u^-_{m,s},u^+_{m,s}]$ and contamination debits
$c_{m,i}$ (or mark the channel for sensitivity).
\Statex 2. Clean-score envelopes
\State Build floor and ceiling contributions $f_{m,i}$ and $g_{m,i}$
(Eqs.~\ref{eq:floor}--\ref{eq:ceil}).
\State Add simultaneous finite-sample radii to obtain
$I_m=[L_m,U_m]$ at level $\alpha_{\rm rank}$.
\Statex 3. Certified leaderboard
\State Certify $m\succ j$ only if $L_m>U_j$; otherwise abstain on that pair.
\State Compute rank sets $R_m=[r_m^{\min},r_m^{\max}]$ and top-$k$ in/out decisions.
\Statex 4. Deployment gates
\State Build admit e-values for $H_m^+:\theta^{\clean}_m\le\tau$ from floors $f$;
$S^+\leftarrow$ e-BH$(\{E_m^+\},\alpha_{\rm gate})$.
\State Build no-go e-values for $H_m^-:\theta^{\clean}_m\ge\tau$ from ceilings $g$;
$S^-\leftarrow$ e-BH$(\{E_m^-\},\alpha_{\rm gate})$.
\State \Return $(I,\mathcal P,\{R_m\},S^+,S^-)$; all unresolved decisions are abstentions.
\end{algorithmic}
\end{algorithm}

\section{Experiments}
\label{sec:exp}
\paragraph{Metrics.} Edge density is the fraction of agent pairs whose clean ordering is
certified (adjacent: the same fraction restricted to leaderboard-neighbor pairs);
rank-set width is the size of an agent's certified rank interval (smaller is sharper).
For validity against a known target, coverage is how often a method's set contains
the true clean ranking and false-dominance is how often it certifies an ordering
that is false under clean performance; the deployment gate is scored by clean-FDR,
the fraction of admitted agents that do not truly clear the clean bar.

\paragraph{Setup.} Real outcomes $Y_{m,i}$ are taken from the public SWE-bench
\citep{swebench} outcome release ($172$ Verified and $81$ Lite agents). We use the public
instance identifiers to define the task universe and repository strata.
The weak-oracle debit for the audited top tier uses the published \textbf{SWE-ABS} expert
adversarial audit ($29$ top Verified agents). A cross-oracle check uses
an open-weights \textbf{Qwen2.5-Coder-32B-Instruct-AWQ} judge on $18$ agents and $720$
patches; this audit supports the SWE-bench edge-removal result in Table~\ref{tab:crossdomain}.
Baselines are naive bootstrap rank CIs, Mogstad simultaneous CIs \citep{mogstad},
Rank-Intervals \citep{rankintervals}, PPI-Ranking \citep{ppiranking}, and the
UTBoost/SWE-ABS point re-rankings. The experiments use $\alpha=0.05$ for rank certificates and
$0.10$ for gates. Beyond the two SWE-bench boards, Experiment~1 runs the same pipeline on six
additional benchmarks---eight boards, five oracle types, and $323$ evaluated systems in
all---detailed in Table~\ref{tab:crossdomain}.

\begin{figure}[t]\centering
\includegraphics[width=0.95\columnwidth]{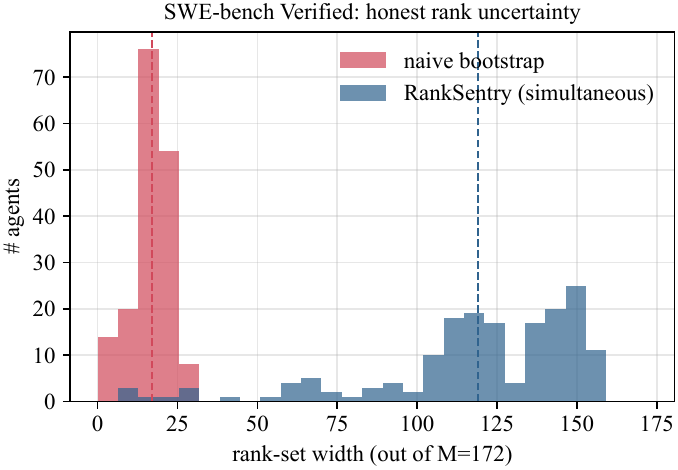}
\caption{{Rank-set width.} The naive bootstrap assigns every agent a similarly narrow
rank set, while the simultaneous certificate spreads them across most of the board---the fine
order suggested by the raw scores is not resolved at current sample sizes.}
\label{fig:rankwidth}
\end{figure}

\subsection{Experiment 1: Certification across Eight Benchmarks (T1)}
\label{sec:realmeasure}\label{sec:decomp}
\textbf{Setup.} We certify the two largest public SWE-bench leaderboards---Verified
($M{=}172$ agents, $n{=}500$ tasks) and Lite ($M{=}81$, $n{=}300$)---at $\alpha{=}0.05$,
sweeping four valid interval constructions (empirical-Bernstein, Hoeffding, betting/WSR, and a
maxT multiplier bootstrap) and, on the $29$-agent tier covered by the SWE-ABS expert audit,
layering the weak-oracle debit and a contamination sweep. Table~\ref{tab:phenomenon}
summarizes these results ($172{+}81$ agents $\times$ up to four constructions $\times$ three
debit layers). The split is consistent across every configuration---the coarse tier structure
is certifiable, whereas close comparisons are not---and the next two paragraphs examine each in turn.

\textbf{Coarse structure is certifiable.} Under the tightest valid configuration (eB$+$maxT,
no debit), RankSentry certifies over half ($57\%$) of all pairwise dominance
relations on Verified, and most agents are certifiably outside the top-$10$
(Table~\ref{tab:phenomenon}). The board's coarse tiers are statistically resolvable.

\begin{table*}[t!]\centering
\small
\begin{tabularx}{\textwidth}{lLcccc}
\toprule
Board / scope & configuration & edge dens.$\uparrow$ & adj.$\uparrow$ & $\#1$ set & width$\downarrow$ \\
\midrule
\multicolumn{6}{l}{Real boards: coarse vs.\ fine (no bias debit)}\\
\multirow{3}{*}{Verified ($M{=}172$)}
 & naive bootstrap (marginal)      & ---            & 1.2\% & $[1,6]$   & 17.1 \\
 & finite-sample simult.\ (eB)     & 0.310          & 0.0\% & $[1,100]$ & 119.0 \\
 & \textbf{tightest valid (maxT)}  & \textbf{0.572} & 0.0\% & $[1,57]$  & 74.2 \\
\multirow{2}{*}{Lite ($M{=}81$)}
 & finite-sample simult.\ (eB)     & 0.057          & 0.0\% & $[1,66]$  & 76.4 \\
 & \textbf{tightest valid (maxT)}  & \textbf{0.341} & 0.0\% & $[1,22]$  & 53.7 \\
\midrule
\multicolumn{6}{l}{Finite-sample vs.\ bias decomposition (Verified; eB$+$Bonf.)}\\
\multirow{3}{*}{Verified ($M{=}172$)}
 & $+$ finite-sample ($c{=}0$)     & 0.310 & 0.0\% & $[1,100]$ & --- \\
 & $+$ contamination $c{=}0.05$    & 0.180 & 0.0\% & $[1,124]$ & --- \\
 & $+$ contamination $c{=}0.10$    & 0.137 & 0.0\% & $[1,140]$ & --- \\
\midrule
$29$-agent tier & finite-sample alone (any debit) & 0.000 & 0.0\% & $[1,29]$ & --- \\
\bottomrule
\end{tabularx}
\caption{{Experiment 1 --- coarse structure certified, close ranks need certification}
($\alpha{=}0.05$; $172{+}81$ real agents, $n{=}500/300$). Columns: width $=$ mean rank-set size;
edge density $=$ fraction of $\binom{M}{2}$ orderings certified; adj.\ $=$ fraction of
leaderboard-adjacent pairs certified; $\#1$ set $=$ certified rank range of the top scorer. Upper
block: two real boards (note the naive bootstrap's tight $17.1$ width against $119$ of $172$ for a
valid simultaneous certificate); lower block: the finite-sample-vs-bias decomposition. Coarse
dominance is certified at density $0.572$, while adjacent pairs and the $\#1$ claim remain unsettled
even before any debit.}
\label{tab:phenomenon}
\end{table*}

\textbf{Close ranks need certification.} The comparisons readers care about most tell the
opposite story. On the same board, no two leaderboard-adjacent agents are distinguishable, and no
agent is certifiable as $\#1$ under any valid construction. Among the $29$ expert-audited top
agents, RankSentry certifies $0$ of $406$ pairwise orderings---with or without the audit debit---so
the headline race is a single statistical tie, and the SWE-ABS point re-ranking is not certified
at this sample size. The same pattern replicates on Lite, a different task universe and agent set,
so it is not an artifact of the union bound. Figure~\ref{fig:rankwidth} contrasts the naive
bootstrap's uniformly narrow rank sets with the simultaneous certificate's board-spanning ones.

\begin{figure}[t]\centering
\includegraphics[width=\columnwidth]{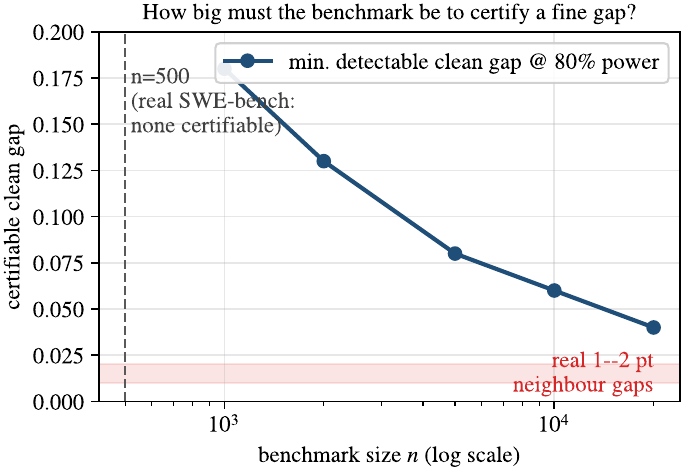}
\caption{{Certifiable clean gap vs.\ sample size.} The minimum clean gap RankSentry can
certify as a top-tier dominance at $80\%$ power shrinks slowly with $n$; at $n{=}500$, the
$1$--$2$ point gaps that separate real leaderboard neighbors remain unresolvable.}
\label{fig:powercurve}
\end{figure}

\begin{figure}[t]\centering
\includegraphics[width=\columnwidth]{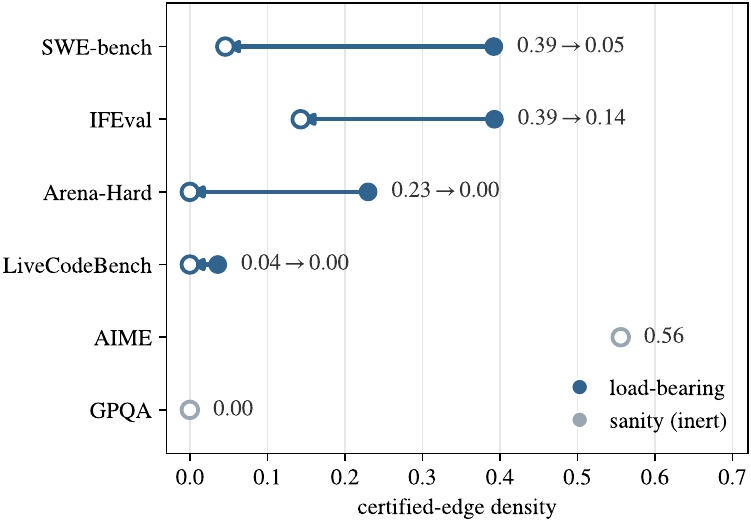}
\caption{{Cross-board certified-edge density.} The same certificate machinery behaves
consistently across benchmarks; where the oracle has measured weakness, the debit lowers the
certified-edge density (filled dot to open dot).}
\label{fig:generality}
\end{figure}

\textbf{It is finite sampling, not the debits.} This matters for how the finding is read: the
ties are a property of the evidence, not an artifact of conservative debiasing. Table~\ref{tab:phenomenon}
(lower block) decomposes the cause. Switching from the naive marginal bootstrap to a simultaneous
finite-sample certificate---with no bias correction at all---already drives adjacent certifiability
to $0\%$; adding contamination only erodes the surviving coarse edges. On the $29$-agent tier, the
edge density is $0.000$ from finite sampling alone, so the audit debit cannot lower it further. A
minimum-detectable-effect analysis makes the limit concrete (Fig.~\ref{fig:powercurve}): at
$n{=}500$, no top-tier operating point is certifiable at $80\%$ power, and the $1$--$2$ point gaps
between real leaderboard neighbors would need roughly $40\times$ today's sample budget to resolve.
A repo-block bootstrap only widens the rank sets, so the ties are not an artifact of assuming
independent instances.

\textbf{The phenomenon is not specific to SWE-bench.} The same pipeline runs unchanged on eight
leaderboards spanning five oracle types---hidden unit tests (SWE-bench Verified/Lite,
LiveCodeBench, SWE-rebench), a program checker (IFEval), an LLM judge (Arena-Hard),
and shuffle-robust answer-matching (GPQA, AIME). Table~\ref{tab:crossdomain} and
Figure~\ref{fig:generality} show that measured oracle weakness reduces certified-edge density;
the contamination-light knowledge board and small-$n$ board remain unchanged, while both
audit-free SWE boards reproduce the finite-sample tie. The Verified row covers the $18$-agent
open-judge span; the full $172$-agent board and expert-audited tier appear in
Tables~\ref{tab:phenomenon} and~\ref{tab:robustgate}.

\begin{table*}[t!]\centering
\small
\begin{tabularx}{\textwidth}{Llccrcc}
\toprule
Board / scope & oracle type & $M$ & $n$ & audit cells & error/leak est.$\uparrow$ & edge dens.\ (pre/post) \\
\midrule
\multicolumn{7}{l}{Certificate-changing --- weak oracle, debit changes the certified conclusion}\\
SWE-bench Verified & hidden unit tests   & $18$ & $500$  & $720$ & $0.29$--$0.51$ & $0.39\,/\,0.05$ \\
IFEval             & program checker     & $8$   & $541$  & $960$     & $0.05$--$0.13$ & $0.39\,/\,0.14$ \\
Arena-Hard         & LLM judge           & $35$  & $499$  & $2{,}240$ & $\mathbf{0.46}$ & $0.23\,/\,0.00$ \\
LiveCodeBench      & unit tests $+$ leak & $8$   & $610$  & $4{,}444$ & $+4.6$pp$^{\dagger}$ & $0.04\,/\,0.00$ \\
\midrule
\multicolumn{7}{l}{Replication / contamination evidence}\\
SWE-bench Lite     & hidden unit tests   & $81$  & $300$  & ---       & --- & $0.34$ / --- \\
SWE-rebench        & unit tests $+$ leak & $1$   & $6{,}306$ & $6{,}306$ & $+6.5$pp$^{\dagger}$ & --- \\
\midrule
\multicolumn{7}{l}{Sanity --- audit leaves the certificate unchanged}\\
AIME               & answer-match        & $9$   & $933$  & $257$     & $0.08$ & $0.56\,/\,0.56$ \\
GPQA-Diamond       & answer-match        & $9$   & $198$  & $198$     & $0.59^{\ddagger}$ & $0.00\,/\,0.00$ \\
\bottomrule
\end{tabularx}
\\[2pt]
{\small $^{\dagger}$ contamination boards report the stale-vs-fresh pass-rate gap
(two-way fixed effects), not an FP rate. $^{\ddagger}$ GPQA reports the option-shuffle flip
rate; the oracle is weak but $n{=}198$ is too small to certify anything, so the audit does
not affect the certificate.}
\caption{{Cross-benchmark generality --- the same certificate machinery across eight real
benchmarks and five oracle types} (Exp~1). Columns: oracle, certified scope ($M$ systems
$\times$ $n$ items), audit volume, error/leak estimate (detected FP, shuffle flip rate, or
stale-vs-fresh pass-rate gap), and
certified-edge density before and after the debit when applicable (``pre/post''; ``---'' means no
post-debit certificate is defined). Each board is compared to itself.
Rows are grouped into certificate-changing cases, replication / contamination evidence, and sanity checks.
Adjacent-pair certifiability is $0\%$ on every board except AIME.}
\label{tab:crossdomain}
\end{table*}

\textbf{The cross-board findings are robust.} They are not single-judge artifacts---the IFEval
and Arena-Hard edge removals hold across two independent $70$B judges from different families---and
the contamination signal is statistically supported: models score significantly higher on pre-cutoff
(stale) LiveCodeBench problems than on fresh ones, corroborated by an older-minus-recent gap on
SWE-rebench.

\subsection{Experiment 2: The Deployment Gate and Its Calibration (T1/T2/T3)}
\label{sec:gatemain}
Abstention is only useful if something still gets decided. Even where scores are too close to
certify a fine order, RankSentry returns an actionable, error-controlled decision---the deployment
gate---and, in particular, an A1-free no-go that relies on none of the audit's upper-bound
assumptions. We first report the decision on the real board (Table~\ref{tab:robustgate}) and then
validate it against a known clean target.

\begin{table*}[t!]\centering
\small
\begin{tabularx}{\textwidth}{Llccc}
\toprule
Gate (direction) & scope & $\tau{=}0.50$ & $\tau{=}0.60$ & $\tau{=}0.70$ \\
\midrule
\multicolumn{5}{l}{Admit ($\theta^{\clean}{>}\tau$; needs A1 $+$ instance independence)}\\
naive e-BH (raw, no debit) & $29$ tier & 29 & 29 & 4 \\
admit (SWE-ABS $u^+$) & $29$ tier & \textbf{26} & 1 & --- \\
admit, human $u^+$ (per-model $95\%$; not joint) & $20$ audited & \textbf{17} & 1 & --- \\
admit, A1-discharged jointly (Bonf.\ $\delta/20$) & $20$ audited & 3 & --- & --- \\
\midrule
\multicolumn{5}{l}{Reject / no-go ($\theta^{\clean}{<}\tau$; A1-free)}\\
no-go (SWE-ABS $u^-$) & full $172$ & \textbf{39} & \textbf{72} & \textbf{127} \\
no-go, repo-cluster (within-repo dep.) & full $172$ & \textbf{6} & \textbf{13} & \textbf{49} \\
\midrule
\multicolumn{5}{l}{Known-target validation (semi-sim): deployment-gate clean-FDR$\downarrow$ vs.\ the $0.10$ target}\\
naive e-BH gate (raw)       & known tgt & \multicolumn{3}{c}{$0.39$--$0.77$ (exceeds target)} \\
\textbf{RankSentry e-BH gate} & known tgt & \multicolumn{3}{c}{\textbf{0.00} (admits a non-vacuous $10/29$)} \\
\bottomrule
\end{tabularx}
\caption{{Deployment gates on real SWE-bench Verified} ($29$ top agents / full $172$-agent
board, e-BH $\alpha{=}0.10$; entries are \#agents certified at each clean bar $\tau$). Admit
($\theta^{\clean}{>}\tau$) requires Assumption~A1 and per-instance independence; reject / no-go
($\theta^{\clean}{<}\tau$) is A1-free. The first human-audit row is a per-model $95\%$
statement, not a joint guarantee; the Bonferroni row is the joint A1-discharged result. The bottom block shows the known-target check (semi-sim): the naive
gate's clean-FDR exceeds its $0.10$ target, whereas RankSentry holds it at $0$ and still admits a
non-vacuous $10/29$. (``---'' $=$ none certified at that bar.)}
\label{tab:robustgate}
\end{table*}

\textbf{The decision (real, full $172$-agent board).} The no-go gate is the primary result. It
certifies $\theta^{\clean}_m<\tau$ by betting on the pass-is-necessary ceiling $g=Y(1-u^-)$, which
uses only the audit's false-positive \emph{lower} bound $u^-$---exactly what an adversarial
detect-only audit like SWE-ABS provides, since true FP $\ge$ detected FP. The certificate
therefore holds whether or not the upper-bound Assumption~A1 does, which is why we lead with it: on
the full $172$-agent Verified board, it places $39/72/127$ agents provably below the $50/60/70\%$
clean bars and stays non-vacuous even under a stricter repo-block cluster-robust e-value
(Table~\ref{tab:robustgate}). The dual admit gate is secondary because it requires both A1 and
instance independence; a random-complete two-reviewer human audit supplies valid per-model A1
bounds for the $20$ agents with public patches, while the simultaneous Bonferroni result admits only
$3/20$. Independence still binds, so the A1-free no-go remains the decision we lead with. A full clean-bar sweep matches
the theory: the no-go count grows smoothly and monotonically while remaining non-vacuous across the grid,
whereas the admit set shrinks as the bar tightens.

\textbf{Does the gate hold where the raw score misleads?} A decision is only worth making if it
stays calibrated under the very bias that inflates the raw score. Two checks say it does. A
real-structured semi-simulation (Appendix~C.3) plants a known clean target inside the real
SWE-bench outcome matrix---preserving cross-agent correlation and per-instance difficulty via a
column bootstrap, injecting the published SWE-ABS per-model FP rates, and adding an
audit-undetectable contamination channel underneath. Against this target, the raw-targeting methods
overclaim (the naive bootstrap makes a false clean-dominance call in $97\%$ of trials) while the
debiased methods hold; the naive e-BH gate exceeds its nominal clean-FDR target and worsens as bias
grows, whereas RankSentry holds clean-FDR at zero across the $\tau$ grid and still admits a
non-vacuous set (Table~\ref{tab:robustgate}, bottom). The same judge-relative pattern appears on
IFEval: relative to a held-out judge, the naive gate again exceeds the $0.10$ FDR target---climbing
toward $0.5$ as the weak-oracle bias grows---while RankSentry stays at $0.00$ in both judge directions.

These outcomes distinguish insufficient evidence from evidence of insufficient performance:
abstention leaves the deployment claim unresolved, whereas a no-go certificate supports
rejection at the specified bar. Both conclusions remain tied to the stated audit and
sampling conditions.

\section{Conclusion}
RankSentry certifies evidence-supported orderings and abstains otherwise. It propagates weak-oracle, contamination, and finite-sample budgets into simultaneous clean-performance intervals, certified partial orders, rank sets, and FDR-controlled deployment gates. Across code, instruction-following, and judge-based leaderboards, coarse tiers remain certifiable, while close comparisons remain unresolved at current sample sizes. The A1-free no-go certificate remains informative without audit-completeness assumptions.

\small
\bibliography{references}

\clearpage
\normalsize
\section*{Technical Appendix}
\setcounter{secnumdepth}{2}
\appendix
\section{Proofs}\label{app:proofs}
\begin{lemma}[Clean-score envelopes]\label{lem:envelopes}
Under Assumptions~A1--A3 and a valid contamination debit, the floor and ceiling
contributions in Eqs.~\eqref{eq:floor}--\eqref{eq:ceil}, with
$\bar f_m=n^{-1}\sum_i f_{m,i}$ and $\bar g_m=n^{-1}\sum_i g_{m,i}$, satisfy
\[
\E[\bar f_m]\le \theta^{\clean}_m \le \E[\bar g_m],
\]
where the expectation is over the task distribution used to define
$\theta^{\clean}_m$.
\end{lemma}

\begin{proof}
Let $I$ denote one draw from the target task distribution. We first prove the
one-draw envelope for $f_{m,I}$ and $g_{m,I}$; the displayed sample-average
statement follows by linearity of expectation.

For the floor, A1 gives
$u^+_{m,s}\ge \Pr(Z{=}0\mid Y{=}1,s)$ in each audited stratum. Hence
\[
\begin{aligned}
&\E\!\left[
  Y_{m,I}(1-u^+_{m,s(I)})\mid s(I){=}s
\right]\\
&\qquad\le \Pr(Y{=}1,Z{=}1\mid s).
\end{aligned}
\]
Averaging over strata and subtracting the per-instance debit, whose average
$\bar c_m$ covers the public-to-clean contamination inflation (A2), gives
$\E[f_{m,I}]\le\theta^{\clean}_m$, hence $\E[\bar f_m]\le\theta^{\clean}_m$.

For the ceiling, the lower FP bound gives
$u^-_{m,s}\le \Pr(Z{=}0\mid Y{=}1,s)$, and A3 gives
$v_{m,i}\ge\Pr(Z{=}1\mid Y{=}0,s(i))$ (with $v=0$ under the
pass-is-necessary default). Therefore, within each stratum,
\[
\begin{aligned}
\E[g_{m,I}\mid s(I){=}s]
&=\Pr(Y{=}1\mid s)(1-u^-_{m,s})\\
&\quad +\E[v_{m,I}(1-Y_{m,I})\mid s(I){=}s]\\
&\ge \Pr(Y{=}1,Z{=}1\mid s)\\
&\quad +\Pr(Y{=}0,Z{=}1\mid s)\\
&=\Pr(Z{=}1\mid s).
\end{aligned}
\]
Averaging over strata yields $\E[g_{m,I}]\ge\theta^{\clean}_m$, hence
$\E[\bar g_m]\ge\theta^{\clean}_m$.
\end{proof}

\begin{proof}[Proof of Theorem~\ref{thm:fwer}]
Work on the simultaneous coverage event
\[
E=\{\forall m:\theta^{\clean}_m\in[L_m,U_m]\},\qquad \Prob(E)\ge1-\alpha .
\]
On $E$, every certified dominance edge is correct:
\[
L_m>U_j
\quad\Longrightarrow\quad
\theta^{\clean}_m\ge L_m>U_j\ge\theta^{\clean}_j .
\]
The same event also bounds each rank. If $L_j>U_m$, then $j$ is a true superior of
$m$, hence
\[
r_m
  \ge 1+\#\{j:L_j>U_m\}
  = r_m^{\min}.
\]
Conversely, every $j$ with $U_j<L_m$ is a true inferior of $m$, so
\[
r_m
  \le M-\#\{j:U_j<L_m\}
  = r_m^{\max}.
\]
Top-$k$ in/out certificates are immediate consequences of these rank bounds. Since
all statements are made on the single event $E$, they hold jointly with probability
at least $1-\alpha$.
\end{proof}

\begin{proof}[Proof of Theorem~\ref{thm:fdr}]
Condition on the audit and contamination budgets. Fix the instances in a
pre-specified, score-independent order (we use instance-id order), and define
\[
\mathcal F_{i-1}=\sigma(f_{m,1},\ldots,f_{m,i-1}).
\]
The betting fraction $\lambda_i\ge0$ is predictable, and the positivity constraint ensures
$1+\lambda_i(f_{m,i}-\tau)>0$. Under the null
$H_m:\theta^{\clean}_m\le\tau$, the required sequential floor condition is
\[
\E[f_{m,i}\mid\mathcal F_{i-1}]
  \le \theta^{\clean}_m
  \le \tau ,
\]
which follows from Lemma~\ref{lem:envelopes} when the ordered betting units are
independent draws after the budgets are fixed. When this is not credible at the
instance level, the same argument is applied to pre-specified cluster means
(Thm.~\ref{thm:reject}).

The experiments use the predictable truncated-Kelly fraction
\[
\lambda_i
= \mathrm{clip}\!\left(
    \frac{\hat\mu_{i-1}-\tau}{\hat\sigma^2_{i-1}},
    0,
    \frac{\gamma}{\tau-a_m}
  \right),
\]
where $\hat\mu_{i-1}$ and $\hat\sigma^2_{i-1}$ use only previous observations.
Here $\gamma\in(0,1)$ is a pre-specified clipping constant. This choice affects power, not
validity; any predictable $\lambda_i$ with positive factors gives the same
validity argument.

Define the capital process
\[
M_t=\prod_{i\le t}\bigl(1+\lambda_i(f_{m,i}-\tau)\bigr).
\]
It is nonnegative and, because $\lambda_t$ is predictable,
\[
\begin{aligned}
\E[M_t\mid\mathcal F_{t-1}]
&=M_{t-1}\Bigl(1+\lambda_t\bigl(\E[f_{m,t}\mid\mathcal F_{t-1}]-\tau\bigr)\Bigr)\\
&\le M_{t-1}.
\end{aligned}
\]
Thus $M_t$ is a supermartingale. Optional stopping gives
\[
\E[E_m]=\E[M_n]\le M_0=1,
\]
so $E_m$ is a valid e-value. The implemented e-BH step rejects the $k^\star$
largest e-values, with
\[
k^\star=\max\{k:E_{(k)}\ge M/(\alpha k)\}.
\]
e-BH controls FDR for any collection of valid e-values under arbitrary dependence
\citep{wangramdas}; therefore the shared-instance dependence across agents is
allowed. The order is pre-specified because $E_m$ is order-sensitive; empirical
order-robustness is reported separately.
\end{proof}

\begin{theorem}[A1-free reject gate and cluster-robust e-values]\label{thm:reject}
The reflected no-go capital is a valid e-value under the null
$H_m^{0}:\theta^{\clean}_m\ge\tau$ using a valid score ceiling: a false-positive lower
bound $u^-$ together with either pass-is-necessary ($v=0$) or a valid false-negative bound
$v$. Replacing instance-level terms by pre-specified cluster means gives valid admit and
reject e-values when the corresponding conditional mean bounds hold across clusters,
while allowing arbitrary within-cluster dependence.
\end{theorem}

\begin{proof}
For the reject gate, set
\[
g_{m,i}=Y_{m,i}(1-u^-_{m,s(i)})+v_{m,i}(1-Y_{m,i}),
\]
where $u^-_{m,s}\le\Pr(Z{=}0\mid Y{=}1,s)$ and
$v_{m,i}\ge\Pr(Z{=}1\mid Y{=}0,s(i))$ (default $v=0$). By construction,
\[
\E[\bar g_m]\ge\theta^{\clean}_m
\]
by Lemma~\ref{lem:envelopes}. For the no-go null
$H_m^{0}:\theta^{\clean}_m\ge\tau$,
use the reflected capital
\[
R_t=\prod_{i\le t}\bigl(1+\lambda_i(\tau-g_{m,i})\bigr),
\]
with predictable $\lambda_i\ge0$ and positive factors. Under $H_m^0$,
the sequential ceiling condition
$\E[g_{m,i}\mid\mathcal F_{i-1}]\ge\theta_m^{\clean}$ gives
\[
\E[\tau-g_{m,i}\mid\mathcal F_{i-1}]
  \le \tau-\theta^{\clean}_m
  \le 0,
\]
so the same one-step argument as above makes $R_t$ a nonnegative supermartingale.
Hence $R_m=R_n$ is a valid e-value, and e-BH on $\{R_m\}$ controls the
false-rejection FDR.

This validity does not use the audit upper bound $u^+$. Therefore, when an adversarial audit
merely detects a lower bound on false positives, the no-go set is still valid without
Assumption~A1, provided the ceiling condition for failures is valid. Under pass-is-necessary,
the raw ceiling $g=Y$ already upper-bounds clean performance; a valid $u^-$ only increases
power.

For the cluster-robust version, partition instances into pre-specified clusters
$C_1,\ldots,C_R$ and process clusters in a fixed order. Define
\[
\begin{aligned}
\bar f_{m,r}
  &=|C_r|^{-1}\sum_{i\in C_r}f_{m,i},\\
\mathcal G_{r-1}
  &=\sigma(\bar f_{m,1},\ldots,\bar f_{m,r-1}).
\end{aligned}
\]
The admit capital
\[
\prod_{r=1}^R\bigl(1+\lambda_r(\bar f_{m,r}-\tau)\bigr)
\]
is a supermartingale under $H_m:\theta^{\clean}_m\le\tau$ whenever
\[
\E[\bar f_{m,r}\mid\mathcal G_{r-1}]
  \le \theta^{\clean}_m
  \le \tau.
\]
This argument treats each cluster as one betting unit and assumes no independence within a
cluster; it only requires the displayed conditional mean bound across the processed cluster
units. Replacing $\bar f$ by the corresponding cluster mean $\bar g_{m,r}$, using the
analogous past filtration
$\mathcal H_{r-1}=\sigma(\bar g_{m,1},\ldots,\bar g_{m,r-1})$, and assuming
$\E[\bar g_{m,r}\mid\mathcal H_{r-1}]\ge\theta_m^{\clean}$ gives the same result for the
reflected reject capital.
\end{proof}

\section{Assumptions}\label{app:assump}
(A1) the audit upper bound covers the true FP rate,
$u^+_{m,s}\ge\Pr(Z{=}0\mid Y{=}1,s)$, at level $\alpha_{\mathrm{aud}}$. When the
audit only detects errors (e.g.\ SWE-ABS), $u^+$ bounds the detected FP, a
lower bound on the true FP; the floor $L_m$ may then over-credit, so dominance and
top-$k$ in-certificates lose their guarantee, while refused positive claims and
deployment no-go certificates (which only get safer as the true FP grows)
remain conservative. The SWE-ABS results are therefore reported as conservative
detected-FP debits, with an incompleteness scale $s\ge1$
(Table~\ref{tab:robustgate}); the corresponding assumption-violation case is shown in simulation
(Table~\ref{tab:misspec}). (A2) fresh cells uncontaminated or
$\bar c_m\ge\theta^{\pub}_m-\theta^{\clean}_m$; (A3) pass-is-necessary ($v{=}0$) or
$v_{m,i}\ge\Pr(Z{=}1\mid Y{=}0,s(i))$---the probability an observed failure
($Y{=}0$) was in fact a correct solution---so that $\E[\bar g_m]\ge\theta^{\clean}_m$ in
Eq.~\eqref{eq:ceil}; note this posterior is large for strong agents, whose failures are
few. (A4, gates) the e-value betting units satisfy the fixed-order conditional mean
bounds stated in the proofs; independent instances, or independent pre-specified clusters
with arbitrary within-cluster dependence, are sufficient. Total miscoverage
$\le\alpha_{\mathrm{aud}}+\alpha_{\mathrm{con}}+\alpha_{\mathrm{rank}}$.

\section{Extended Experimental Results}\label{app:extended}
This appendix supplements the two main experiments with details compressed in the main text, grouped by the
idea each analysis supports. For the \emph{finite-sample limit}: the minimum-detectable-effect
analysis. For \emph{cross-oracle generality}: the per-board IFEval, LiveCodeBench, Arena-Hard,
GPQA, and AIME instantiations, the open-weights judge calibration, and the audit-budget recovery.
For the \emph{ceiling-deflation mechanism} that carries the partial order: its dedicated ablation.
For the \emph{deployment decision}: the baseline comparison, the misspecification stress test, the
component ablations, the per-agent gate detail, the human micro-audit that discharges A1, and the
decision-value and prespecified-reversal analyses.

\begin{figure}[t]\centering
\includegraphics[width=\columnwidth]{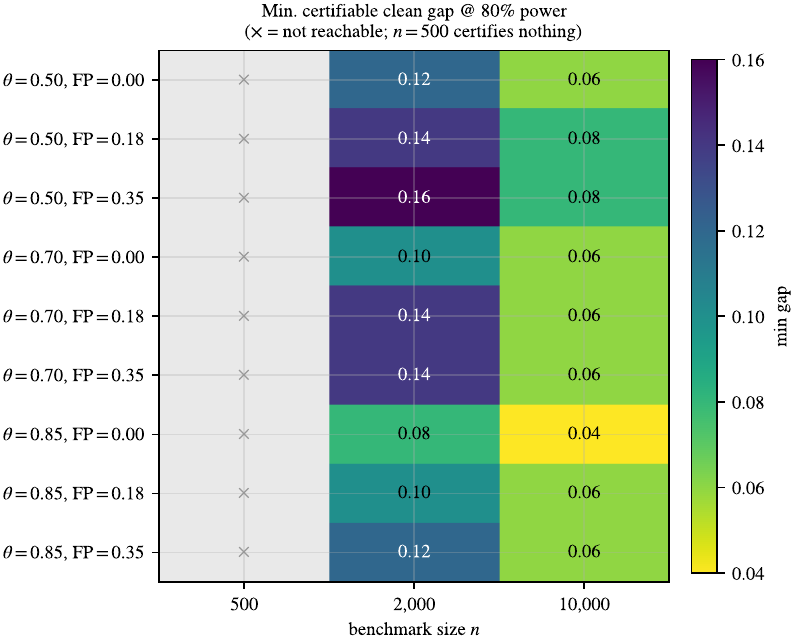}
\caption{{Benchmark size for certifiable clean gaps} (supports Experiment~1). Minimum clean gap RankSentry certifies as a top-tier dominance at
$80\%$ power, over a $(\theta,\mathrm{FP})$ grid $\times$ benchmark size $n$ (semi-sim, audit
budget $n/2$; ``$\times$'' $=$ not reachable in range). The $n{=}500$ column certifies nothing
anywhere; both a weaker audit (higher FP) and a higher base rate $\theta$ increase the required
$n$, so the resolution limit is robust to the operating point.}
\label{fig:mde}
\end{figure}

\subsection{Ceiling Deflation and the Partial-Order Mechanism}
\label{sec:ceilmain}
This section isolates RankSentry's distinctive mechanism. A debiased floor is only a conservative FP
penalty on the lower endpoint; what sets RankSentry apart is that it also \emph{deflates} the upper
endpoint $U_m$ of an FP-heavy high scorer, using the audit's one-sided lower bound $u^-$ on its FP
rate. That deflation can lift a cleaner model's floor $L_m$ above a dirtier higher scorer's ceiling
$U_j$ and certify a clean reversal of the raw order---without the audit upper bound A1. Prior
debiased evaluation moves a floor or point estimate toward the clean score; certifying a reversal by
deflating a dirtier leader's ceiling from a one-sided lower bound is, to our knowledge, specific to
RankSentry. To separate this from a floor-only penalty, we toggle a single term across three
variants---\textbf{raw} (no audit), \textbf{floor-only} (debiased floor, raw ceiling), and
\textbf{full} (floor $+$ ceiling deflation)---first on a real board, then in a controlled
semi-simulation (Table~\ref{tab:ceilabl}).

On real data (IFEval, $8$ models), ceiling deflation already changes the certificate, adding a
dominance edge over floor-only (from $3$ to $4$), but it certifies no outright reversal at the real audit
budget---consistent with the prespecified reversal scan later in this appendix. This is the expected
finite-sample outcome, not a limitation of the mechanism: the reversal gaps seen on real boards sit in
the regime where the minimum-detectable-effect analysis (Fig.~\ref{fig:mde}) puts family-wise
certification at $n$ on the order of $10^4$, far beyond any current board. To exercise the mechanism
outside that power-limited regime, we use a controlled semi-simulation (tier T3: estimator
validation, not a measurement of real ability) with real SWE-ABS FP magnitudes, a planted
clean-skill ladder, and larger $n$. There, the three variants separate cleanly: raw certifies a
false-dominance edge in every trial (driving coverage to $0$); floor-only is valid but recovers zero reversals,
collapsing to a one-sided gate; and only the full method recovers clean reversals ($1.83$ per trial,
all correct) with more edges and tighter ranks with zero false-dominance. The partial order is thus
carried specifically by ceiling deflation---without it, RankSentry reduces to an ordinary conservative
lower-bound gate.

\begin{table*}[t]\centering
\small
\begin{tabularx}{\textwidth}{lLcccc}
\toprule
Regime & variant & certified edges$\uparrow$ & reversals$\uparrow$ & false-dom.$\downarrow$ & coverage$\uparrow$ \\
\midrule
\multirow{3}{*}{IFEval (real)} & raw (no audit) & 9 & 0 & --- & --- \\
 & floor-only & 3 & 0 & --- & --- \\
 & \textbf{full (floor$+$ceiling)} & \textbf{4} & 0 & --- & --- \\
\midrule
\multirow{3}{*}{semi-sim} & raw (no audit) & 50.3 & 0.00 & 1.000 & 0.000 \\
 & floor-only & 28.7 & 0.00 & 0.000 & 1.000 \\
 & \textbf{full (floor$+$ceiling)} & \textbf{38.4} & \textbf{1.83} & \textbf{0.000} & \textbf{1.000} \\
\midrule
\multirow{3}{*}{semi-sim $+$contam} & raw (no audit) & 42.5 & 0.00 & 1.000 & 0.007 \\
 & floor-only & 23.4 & 0.00 & 0.000 & 1.000 \\
 & \textbf{full (floor$+$ceiling)} & \textbf{30.9} & \textbf{0.53} & \textbf{0.000} & \textbf{1.000} \\
\bottomrule
\end{tabularx}
\caption{{Ceiling-deflation ablation} (toggles only the audit's ceiling term $u^-$).
The mechanism metric is reversals (clean orderings that contradict the raw score); validity is
read from false-dominance (should be $0$) and clean-ranking coverage (should be
$\ge1{-}\alpha$); the certified-edges column counts certified dominance relations. Top: a real board
(IFEval; no known clean truth, so false-dominance and coverage are N/A), where ceiling deflation recovers
an extra edge (from $3$ to $4$). Bottom: a controlled semi-sim ($300$ trials) where only ceiling
deflation recovers clean reversals while floor-only stays reversal-free and raw certifies
false dominance in every trial.}
\label{tab:ceilabl}
\end{table*}

Two component ablations isolate the gate mechanism: each debit (weak-oracle $u^+$
and contamination) changes decisions in the corresponding biased regime, and the debiasing step inside the gate
is what provides FDR control. Each single-debit variant exceeds the clean-FDR target only when the other
bias channel dominates, and removing debiasing entirely pushes clean-FDR up to $0.49$, so each
channel contributes to the controlled decision rule.

\subsection{Experiment 1: Cross-Benchmark Generality and Cross-Oracle Audits}
\label{sec:arena}\label{sec:crossdomain}
RankSentry needs only a weak automatic verifier with one-sided over-crediting (optionally plus
contamination), so nothing about it is code-specific. This section gives the per-board details behind
the eight-benchmark summary of the main text (Table~\ref{tab:crossdomain}), across all five oracle
types---an LLM judge (Arena-Hard), a deterministic program checker (IFEval), unit tests with
staggered contamination (LiveCodeBench, SWE-rebench), and shuffle-robust answer-matching (GPQA,
AIME). The two instantiations that most directly support the main findings are the held-out-judge
gate-FDR check on IFEval and the within-problem contamination measurement on LiveCodeBench; the
Arena-Hard, GPQA, and AIME transfers, the per-model IFEval table, and the audit-budget sweep
follow.

\paragraph{IFEval (program checker), an edge-removal analogue of SWE-bench.} The cleanest
cross-oracle test is a board with no code and no LLM-judge score at all---a purely deterministic,
purely linguistic oracle. We run RankSentry on \textbf{IFEval} \citep{ifeval} ($541$
verifiable-instruction prompts) with eight open-weights models spanning five families and two
generations (Qwen2.5-$\{$7,14,32$\}$B, Qwen3-8B, Llama-3.1-8B, Mistral-7B-v0.3, Mistral-Nemo,
Phi-3.5-mini). The weak oracle is Google's official program checker ($Y_{m,i}{=}1$ iff the response
meets every formal constraint, e.g.\ ``$\ge300$ words,'' ``no commas''). Crucially, this checker has
the same over-crediting failure mode that hidden tests have for code: a reply can satisfy every
constraint with padded or off-topic content---form without substance. A strong judge (Qwen2.5-72B)
re-reads each weak-passed response for genuine task completion, and the detected substance-failure
rate becomes $u^+$ (family-wise $\delta_{\mathrm{aud}}{=}0.05/M$). Because that bias concentrates in
the weaker models, the audit debits lower-ranked models more---the structure that reshapes code
boards---and here it does the same: certified-edge density falls from $0.393$ to $0.143$ (removing $7$
of $11$ edges), and the $60\%$ gate drops from $4$ agents to $1$, a linguistic-domain echo of the
SWE-bench gate from an entirely different modality and oracle. The result is not one judge's quirk:
re-judging with an independent Llama-3.3-70B judge agrees on $93.8\%$ of cells and yields the same
near-total abstention.

\paragraph{Cross-judge clean-FDR validation on IFEval.}
\label{sec:gateval}

\begin{figure}[t]\centering
\includegraphics[width=\columnwidth]{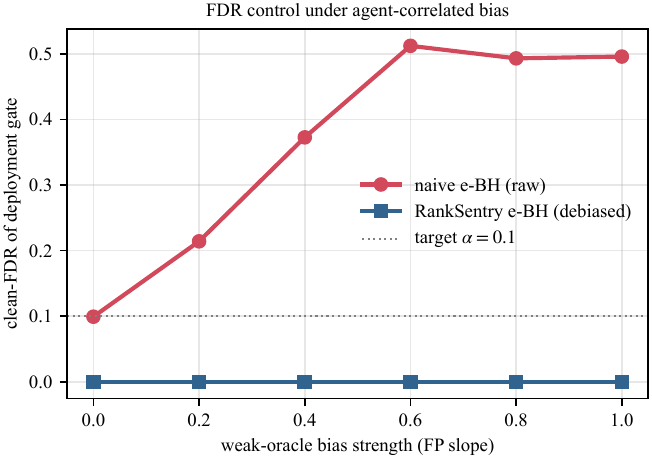}
\caption{{The gate remains calibrated where raw selection exceeds the target} (Exp~2). Clean-FDR of
the deployment gate vs.\ weak-oracle bias strength (agent-correlated FP). The naive e-BH gate
(red) exceeds its own nominal target $\alpha{=}0.1$ and rises toward $0.5$ as bias grows;
RankSentry's debiased gate (blue) holds clean-FDR at $0$ throughout. This is the visual companion
to the point estimates in Table~\ref{tab:realstruct}.}
\label{fig:fdrbias}
\end{figure}
The known-target check above uses a semi-simulation; IFEval adds a real-board version with less
circularity. The gate debits the format-checker score with one judge's detected substance-FP, while
the clean target each model is scored against is defined by a \emph{different} $70$B judge that
never touches the debit. When we bootstrap the $541$ prompts ($B{=}500$) and measure the empirical
clean-FDR of the admitted set (in both judge directions, Table~\ref{tab:gateval}), the naive e-BH gate
again exceeds its target on real data (up to $0.25$), while RankSentry holds clean-FDR at $0.00$ at
every bar and in both directions, at the cost of power. The held-out judge is a proxy, not human
gold; App.~\ref{sec:humananchor} shows that a human micro-audit agrees with it (if anything, the human audit is
stricter) and that swapping in the human anchor only tightens the gate.

\begin{table}[t]\centering
\small
\begin{tabular}{lccc}
\toprule
method & clean-FDR$\downarrow$ & \#adm.\ & FNR \\
\midrule
\multicolumn{4}{l}{debit $=$ Qwen, truth $=$ Llama}\\
naive e-BH & 0.249 & 3.0--6.5 & 0.03--0.15 \\
\textbf{RankSentry} & \textbf{0.000} & 0.3--4.6 & 0.35--0.89 \\
\midrule
\multicolumn{4}{l}{debit $=$ Llama, truth $=$ Qwen}\\
naive e-BH & 0.154 & 3.1--6.5 & 0.03--0.27 \\
\textbf{RankSentry} & \textbf{0.000} & 0.0--3.6 & 0.49--1.00 \\
\bottomrule
\end{tabular}
\caption{{Cross-judge gate-FDR validation} (IFEval, $B{=}500$ prompt bootstraps;
clean target $=$ held-out judge, debit $=$ other judge). Worst-case values over $\tau$ are shown.
Naive e-BH exceeds the clean-FDR target $\alpha{=}0.10$ on real data; RankSentry holds it at
$0$ in both directions, with lower power. FNR is the false-negative rate relative to the
held-out clean target.}
\label{tab:gateval}
\end{table}

\paragraph{A real multi-model contamination analysis (LiveCodeBench).}
\label{sec:lcbcontam}
This is where the contamination channel earns its place: a real board on which we can both
\emph{measure} leakage and see what debiting it does to the certificate. We score $8$ open code
models with documented training cutoffs ($2023$-$01$ to $2024$-$10$; deepseek-coder, CodeLlama,
StarCoder2, DeepSeek-Coder-V2-Lite, Yi-Coder, Qwen2.5-Coder, Qwen2.5, OpenCoder) on $610$
date-stamped LiveCodeBench \citep{livecodebench} \texttt{stdin} problems, running pass@1 against the
official tests. Staggered cutoffs make a within-problem, within-model comparison possible: the same problem is pre-cutoff
(``stale,'' possibly seen) for some models and post-cutoff (``fresh'') for others, so a
problem\,$\times$\,model two-way fixed-effects regression estimates the association of pass@1 with the stale indicator,
holding problem difficulty and model effects fixed. Models score
$+4.6$ points higher on stale problems ($95\%$ CI $[1.1,8.2]$, $p{=}0.010$, cluster-robust by
problem), the effect vanishes under a cutoff-shuffling placebo ($-0.3$), and it survives buffer,
leave-one-model-out, and drop-Qwen robustness checks---an association consistent with leakage rather than simple
difficulty drift. Feeding a conservative per-model upper-bound debit $c_m^+$ (one-sided cluster bootstrap at
Bonferroni level $\delta/M_{\rm eff}$ over the $M_{\rm eff}{=}6$ identifiable models; the other two
are abstained on, not assumed clean) collapses certified-edge density from $0.036$ to $0.000$. The two
steps stay cleanly separated: the regression is only \emph{evidence} that leakage exists, whereas
RankSentry's validity rests solely on $c_m^+$ being a true upper bound---so the certificate moves only
when the debit is applied conservatively within problems, and a placebo debit leaves it untouched.

\paragraph{Open-weights LLM-judge audit.} An auxiliary open-weights judge
(Qwen2.5-Coder-32B-Instruct-AWQ) complements the SWE-ABS expert audit on $18$ agents spanning the
full Verified score range ($720$ patches judged against the gold patch). The two audits agree on the
substance: the judge's median FP among passes ranges from $0.29$ (relaxed rubric) to $0.51$ (strict),
bracketing the SWE-ABS expert median of $0.18$. On the $20$ audited agents with public patches, the
judge is, if anything, slightly stricter than the expert on most, so it serves as a conservative
auxiliary bound, not a replacement for expert adjudication. As with the expert audit, the judge
\emph{detects} rather than upper-bounds the true FP, so using it as $u^+$ only makes the no-go and
abstention conclusions safer, never the positive in-certificates. The effect is material: the
relaxed correction reduces the $60$ finite-sample-certifiable dominance edges among these $18$ agents
to $7$ (an $88\%$ reduction), and the strict correction removes all of them, leaving
no agent certifiable as $\#1$. This $18$-agent open-judge board is the SWE-bench row of Table~\ref{tab:crossdomain}.

\begin{figure*}[t]\centering
\includegraphics[width=0.9\textwidth]{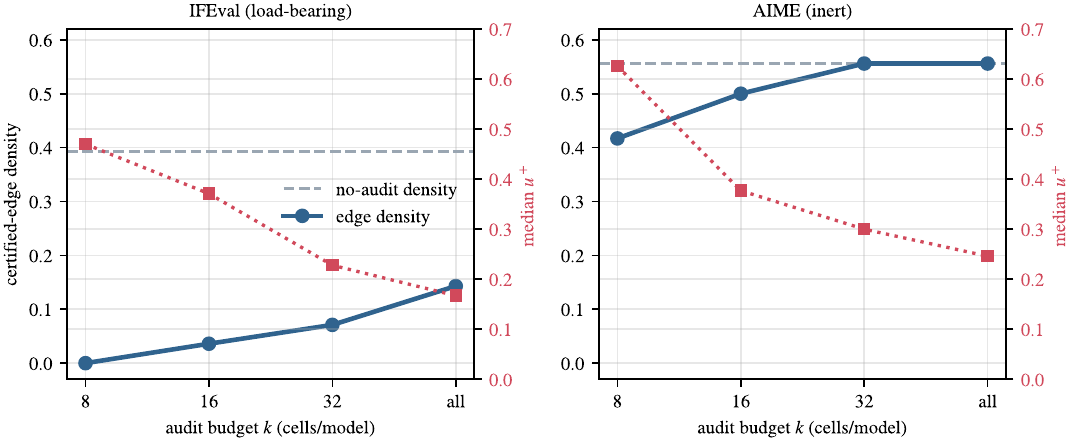}
\caption{{Audit-budget recovery} (subsampling judged cells, $200$ resamples/$k$). As
$k$ grows, the CP bound $u^+$ (red, right axis) tightens and certified-edge density (blue,
left axis) recovers toward the no-audit baseline (gray dashed). IFEval stabilizes
below the no-audit baseline (audit changes the certificate); AIME converges back to it (no audit effect)---so
abstention at small $k$ is conservative, not an artifact.}
\label{fig:auditbudget}
\end{figure*}

\paragraph{Audit-budget sweep and edge recovery.} The Clopper--Pearson $u^+$ bound is loose at
small audit budgets ($16$ cells/model on Arena, $40$--$60$ on IFEval/AIME), so we check whether the
edge removals are merely an artifact of a thin audit. Subsampling the already-judged cells at
$k\in\{8,16,32,\text{all}\}$ ($200$ resamples each) and recomputing the board
(Fig.~\ref{fig:auditbudget}) shows exactly the behavior valid finite-sample bounds should have: as
$k$ grows, $u^+$ tightens and the certified conclusions recover toward the no-audit board (IFEval from
$0.00$ to $0.14$, AIME from $0.42$ to $0.56$). Small-budget over-abstention is therefore conservatism,
not error---and the two boards separate informatively: AIME converges back to its no-audit
certificate, while IFEval stabilizes strictly below it.

\paragraph{Arena-Hard (LLM judge).} On \textbf{Arena-Hard} \citep{arenahard} ($35$ models $\times$
$499$ prompts), the weak oracle is the GPT-4 judge (a ``win'' over a fixed baseline). An LLM judge is
two-sided---it can also miss a real win---so both channels are audited: two prespecified strong
adjudicators from different families (Qwen2.5-72B, Llama-3.3-70B), position-averaged, re-adjudicate
weak-positives (yielding $u^+$) and weak-negatives (yielding $v^+$) per model. The clean estimand is thus
``win under the adjudicator,'' and, as with SWE-ABS, the detected rates are relative disagreement,
not absolute. Two things follow. First, the finite-sample tie replicates on a board with no tests at
all: no adjacent pair is certifiable, and the raw $\#1$ is only $[1,2]$ (RankSentry width $27$ vs.\ the
bootstrap's $7$). Second, the audit is decisive: the adjudicators overturn a median of $\sim\!44\%$ of
the judge's positive verdicts---consistently across both adjudicator families---and propagating even
this loose $16$-cell bound erases every certified edge (edge density drops from $0.23$ to $0.00$, and the gate is empty at every bar).
Under an adjudicator-relative audit, no judge-board comparison here survives.

\paragraph{Null-audit sanity checks on GPQA and AIME.}
\label{sec:reasoning2}
A calibrated framework must also do nothing when nothing is warranted---otherwise a uniformly
pessimistic debit could masquerade as ``certificate-changing.'' Two open-weights reasoning boards
($9$ models; greedy decoding) test this. On \textbf{GPQA-Diamond} \citep{gpqa} ($198$ graduate
science MCQs, oracle $=$ letter-match), the audit re-presents each question under a random option
permutation: a striking median of $\sim\!59\%$ of ``correct'' answers do not survive the reshuffle
($u^+$ median $0.76$). Yet the certificate does not move---at $n{=}198$, the board already has zero
certified edges---a clean small-$n$ abstention. On \textbf{AIME} ($933$ competition-math problems
\citep{mathdataset}, oracle $=$ final-integer match), the order \emph{is} certifiable ($55.6\%$ of
edges at $n{=}933$); a strong grader flags few of the top models' successes but most of the weak
models' rare hits, and because those sit in models already ranked last, propagating $u^+$ leaves the
board unchanged, still at $0.556$. AIME's contamination test is likewise a null: its
staggered-cutoff stale coefficient is \emph{negative} ($-0.156$, placebo $-0.026$)---an era
confound, not leakage (which would be positive)---so the one-sided debit is $c^\ast{=}0$ and none is
applied. In both cases, the audit correctly reports ``no change.''

\subsection{Experiment 2: Deployment Gate, Robustness, and Validity}\label{app:gaterobust}

\begin{figure*}[t]\centering
\includegraphics[width=0.86\textwidth]{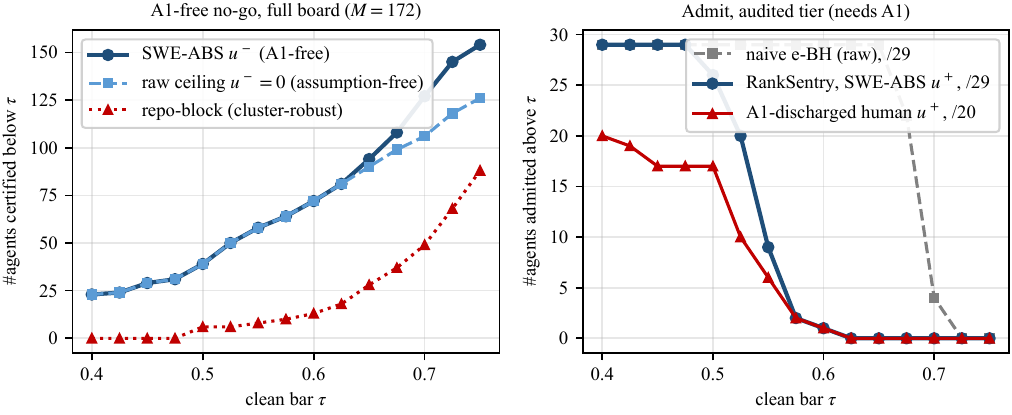}
\caption{{Deployment-gate curves over the full clean-bar grid} (Exp~2; real SWE-bench
Verified, e-BH $\alpha{=}0.10$, $15$ bars $\tau\in[0.40,0.75]$). Left: the A1-free
no-go on the full $172$-agent board grows smoothly and monotonically, remaining non-vacuous at
every bar and non-trivial even under the conservative repo-block e-value. Right: the admit
set on the audited tier shrinks as the bar tightens---naive e-BH admits nearly all $29$
agents while the debiased gate refuses those admissions.}
\label{fig:gatesweep}
\end{figure*}

\paragraph{Breakdown points for the A1-conditional admit set.} For the
admissions that do need A1, the binary ``conditional'' label is replaced by a
per-agent breakdown point: the largest factor $s_m$ by which the detected FP can be
inflated (i.e.\ the audit can under-detect) before that agent's e-BH certificate no longer holds.
The admitted set is unevenly robust to audit incompleteness: the cleanest admissions
(lowest detected FP) survive even when the audit misses well over twice its detected false positives,
whereas the dirtiest admitted agents break even at the nominal audit; most admissions are
sensitive when the audit misses more than about a quarter of the true false positives.

\paragraph{Repository-cluster sensitivity of the admit set.} SWE-bench
instances cluster heavily by repository, with a few large repositories dominating the task
set, and each betting e-value is a product over instances. We recompute the gate with a cluster-robust
e-value that bets on per-cluster block means, so each $E_m$ is a supermartingale over the
cluster filtration---valid under arbitrary within-cluster dependence
(Thm.~\ref{thm:reject}); the result reflects sensitivity to the assumed dependence
granularity, not a single binary conclusion. Treating each whole repository as one dependent block
is maximally conservative and admits no agent at any
bar; a subsystem-level (module) model---weaker than
the iid gate and stronger than whole-repo---recovers a non-vacuous admit set at moderate bars,
and file-level clustering (approaching iid) recovers most of the iid admissions.
The admit set is thus cluster-robust at moderate bars under a subsystem-level model
but sensitive at the strictest bar unless dependence is near-iid, so we treat the A1-free
no-go---non-vacuous at every granularity on the full board even under whole-repo clustering---as the
primary deployment result.

\paragraph{Discharging A1 with a random-complete human audit.} A1 itself can be
discharged---not merely assumed---for the agents whose patches are public, by replacing
the adversarial detected-FP lower bound with a genuine upper bound from a
uniform-random, best-effort-complete human review. Two reviewers independently labeled a
pre-specified random sample of $40$ passing patches per agent and reconciled disagreements to consensus ($800$
patches over the $20$ of $29$ agents that provide public patches; the other $9$ lack public
patches and stay A1-conditional). Because the sample is random and labeled to identify all errors, the
Clopper--Pearson upper bound is a valid $u^+$ relative to a careful human reading, so the
resulting admit set is A1-discharged. At a per-model $95\%$ bound ($u^+$ median
$0.229$), $17$ of the $20$ audited agents clear a $50\%$ bar ($1$ at $60\%$); a family-wise
A1-discharge requires all $20$ bounds jointly, so at the simultaneous Bonferroni level ($\delta/20$;
$u^+$ median $0.317$), the admitted set shrinks to $3$ of $20$ (Table~\ref{tab:robustgate}).
Even when A1-discharged, the admit set is still not
cluster-robust---it falls to $0$ under the repo-block e-value---so the A1-free no-go remains
the primary deployment result, with the full-board no-go staying non-vacuous under repo-block clustering.

\paragraph{Baseline coverage of the clean ranking.} In clean and mildly biased regimes, every method
is valid (clean-rank coverage $\ge0.99$; omitted from Table~\ref{tab:baseline}). Two adversarial
regimes separate them. Under weak-oracle bias, the naive bootstrap covers the clean ranking just
$2\%$ of the time and makes a false clean-dominance claim in $73\%$ of trials, and the raw-targeting
Mogstad and Rank-Intervals CIs---valid for the \emph{public} order---cover the clean ranking in only
$56$--$58\%$ of trials. Under contamination, even PPI-Ranking, which debiases the judge but not contamination,
drops to $63\%$ coverage ($0.38$ false-dominance). RankSentry alone stays valid in both regimes ($1.00$
coverage, $0.00$ false-dominance), because it budgets both channels; the price is lower power. We are
candid about where that margin comes from: with only the weak-oracle channel active, PPI-Ranking is
fully competitive and certifies far more edges. RankSentry's added value is specifically the
contamination channel, finite-sample validity, and the FDR gate---not a larger edge count.

\begin{table*}[t]\centering
\small
\begin{tabularx}{\textwidth}{Llcccc}
\toprule
& & \multicolumn{2}{c}{weak-oracle} & \multicolumn{2}{c}{contamination}\\
\cmidrule(lr){3-4}\cmidrule(lr){5-6}
Method & targets & coverage$\uparrow$ & false-dom.$\downarrow$ & coverage$\uparrow$ & false-dom.$\downarrow$\\
\midrule
Naive bootstrap rank CI & raw & 0.02 & 0.73 & 0.21 & 0.73\\
Mogstad simult.\ CI \citep{mogstad} & raw & 0.56 & 0.58 & 0.44 & 0.56\\
Rank-Intervals \citep{rankintervals} & raw & 0.58 & 0.58 & 0.43 & 0.57\\
PPI-Ranking \citep{ppiranking} & judge-deb.\ & 1.00 & 0.00 & 0.63 & 0.38\\
\textbf{RankSentry} & \textbf{clean} & \textbf{1.00} & \textbf{0.00} & \textbf{1.00} & \textbf{0.00}\\
\bottomrule
\end{tabularx}
\caption{{Baseline comparison} (semi-sim, $\alpha{=}0.05$, $300$ trials):
simultaneous coverage of the true clean ranking (known by construction in the semi-sim)
and family-wise false-dominance,
under weak-oracle (``adversarial'') and contamination bias. RankSentry remains valid
under both.}
\label{tab:baseline}
\end{table*}

The comparison is intentionally metric-based: the rank-inference baselines are evaluated by
clean-rank coverage and false-dominance, while the gate comparisons are evaluated by clean-FDR
and admitted-set size.

\paragraph{Real-structured semi-simulation.} Table~\ref{tab:realstruct} gives the point
estimates behind the validity discussion in Experiment~2: a known clean target injected
into the real $29$-agent Verified structure (real cross-agent correlation via a column bootstrap,
real SWE-ABS per-model FP rates, and an audit-undetectable contamination channel). The
raw-targeting methods overclaim, while the debiased methods stay valid, and RankSentry's gate holds
clean-FDR at zero while still admitting a non-vacuous set.

\begin{table*}[t]\centering
\small
\begin{tabularx}{\textwidth}{Llcccc}
\toprule
& & \multicolumn{2}{c}{weak-oracle} & \multicolumn{2}{c}{$+$ contamination}\\
\cmidrule(lr){3-4}\cmidrule(lr){5-6}
Method & targets & coverage$\uparrow$ & false-dom.$\downarrow$ & coverage$\uparrow$ & false-dom.$\downarrow$\\
\midrule
Naive bootstrap & raw & 0.00 & 0.97 & 0.00 & 0.80\\
Mogstad \citep{mogstad} & raw & 0.90 & 0.69 & 0.97 & 0.30\\
Rank-Intervals \citep{rankintervals} & raw & 0.94 & 0.61 & 0.98 & 0.23\\
PPI-Ranking \citep{ppiranking} & judge-deb. & 1.00 & 0.003 & 1.00 & 0.00\\
\textbf{RankSentry} & clean & \textbf{1.00} & \textbf{0.00}\,\checkmark & \textbf{1.00} & \textbf{0.00}\,\checkmark\\
\midrule
\multicolumn{6}{l}{Deployment-gate clean-FDR (target $0.10$; worst $\tau\in\{.45,.50,.55,.60\}$):}\\
Naive e-BH gate & raw & \multicolumn{2}{c}{0.39 ($\tau{=}.60$)} & \multicolumn{2}{c}{0.77 ($\tau{=}.60$)}\\
\textbf{RankSentry e-BH gate} & clean & \multicolumn{2}{c}{\textbf{0.000}\,\checkmark} & \multicolumn{2}{c}{\textbf{0.000}\,\checkmark}\\
\bottomrule
\end{tabularx}
\caption{{Real-structured semi-sim} ($29$ real SWE-ABS-audited Verified agents,
real outcome correlation via column bootstrap, real SWE-ABS per-model FP rates; $300$
trials, $\alpha{=}0.05$, gate $\alpha{=}0.10$). Top: simultaneous coverage of the
known clean ranking and family-wise false-dominance. Bottom: deployment-gate
clean-FDR vs.\ the known bar. Raw-targeting methods can report more confidence than the clean target supports; the debiased
valid methods hold. For error columns (false-dom., clean-FDR), lower is better;
$0.00\,\checkmark$ marks RankSentry driving the error to zero.}
\label{tab:realstruct}\label{sec:realstruct}
\end{table*}

\paragraph{Misspecification stress test beyond modeled bias.}
\label{sec:misspec}
The baseline comparison uses the bias channels explicitly modeled by RankSentry. The
misspecification stress test evaluates whether the guarantee depends on that exact
simulation structure by measuring RankSentry's guaranteed object---simultaneous interval coverage of $\theta^{\clean}$ (Theorem~\ref{thm:fwer})---under
weak-oracle/contamination shapes RankSentry never assumes, and under a deliberate
violation of its audit assumption. When the false-positive rate is anti-correlated
with skill (the motivating case), reversed (stronger agents game tests more),
independent of skill, or when contamination is homogeneous, RankSentry maintains
coverage at $1.00$ with $0$ false dominance, while the bias-blind bootstrap makes a
false clean-dominance claim in up to $98\%$ of trials---RankSentry's validity rests on
the audit bounding whatever bias is present, not on its shape. The control is
the last row: in an illustrative incomplete-audit regime where the audit
detects only $40\%$ of true FPs (mirroring the concern that an adversarial audit such
as SWE-ABS reports a lower bound, without asserting that $40\%$ is its true detection
rate), $u^+$ under-bounds the true FP, the floor over-credits, and interval coverage
falls to $0.00$. This diagnostic shows that RankSentry's
guarantee tracks the supplied bounds: when A1 is violated, coverage degrades. Accordingly,
SWE-ABS debits are treated as conservative lower-bound evidence, with audit incompleteness swept
(Table~\ref{tab:robustgate}). The last two rows stress the other bound, A3: when
the weak oracle also under-counts (a $10\%$ test false-negative rate), the clean
ceiling needs $v$ to bound $\Pr(Z{=}1\mid Y{=}0)$, the probability that an observed failure
was truly correct. With $v{=}0$ (false negatives ignored), coverage falls to $0.03$;
supplying a valid bound restores it to $1.00$ (at the cost of wider intervals and fewer
certified edges). As with A1, validity tracks whether the bound holds, in either
direction.

\begin{table}[t]\centering
\small
\begin{tabularx}{\columnwidth}{Lccc}
\toprule
Regime (true bias) & \multicolumn{2}{c}{RankSentry} & naive \\
 & int.\ cov.$\uparrow$ & f-dom.$\downarrow$ & f-dom.$\downarrow$\\
\midrule
neg-skill FP (motivating) & \textbf{1.000} & 0.000 & 0.017 \\
pos-skill FP (reversed) & \textbf{1.000} & 0.000 & 0.000 \\
skill-independent FP & \textbf{1.000} & 0.000 & 0.983 \\
homogeneous contamination & \textbf{1.000} & 0.000 & 0.000 \\
\midrule
incomplete audit (A1 viol.) & \textbf{0.000} & 0.000 & 0.053 \\
test false-neg (A3 viol.) & \textbf{0.027} & 0.000 & 0.000 \\
test false-neg, A3 bounded & \textbf{1.000} & 0.000 & 0.000 \\
\bottomrule
\end{tabularx}
\caption{{Misspecification stress test} (semi-sim, $\alpha{=}0.05$, $300$
trials). RankSentry's simultaneous interval coverage of the clean estimand holds
under bias shapes it does not assume (rows 1--4), where the bias-blind bootstrap falls below target coverage,
drops only when a bound assumption is knowingly violated---A1 (row 5) or A3 (row
6)---and recovers when a valid bound is supplied (row 7). Rows 5--6 keep RankSentry's
false-dominance at $0$ because the mis-crediting there is monotone in skill; it is interval
coverage that falls below target.}
\label{tab:misspec}
\end{table}

\paragraph{Per-agent deployment-gate detail and contamination sensitivity.}
On Verified (all-stale), certified-edge density falls monotonically with the assumed
contamination inflation $c$---$0.310\,(c{=}0)$, $0.180\,(0.05)$, $0.137\,(0.10)$,
$0.072\,(0.20)$, $0.038\,(0.30)$---so under a $30\%$ allowance, only the coarsest
tier separations remain certifiable.

The single $\tau{=}0.60$ survivor of the gate (Table~\ref{tab:robustgate}) illustrates
the decision rule. It is not the agent with the highest raw pass rate (it ties for
first at $0.792$): it is selected because it has the lowest detected FP ($0.137$), so its debiased score
($0.683$) and betting e-value ($8337$, vs.\ the e-BH threshold $M/\alpha=290$) clear
the bar while the runner-up with the same raw score (detected FP $0.176$, e-value $60$)
does not. This is the floor debit operating inside the admit gate: a cleaner agent is
certified over dirtier agents with identical or higher raw scores---the real-data case
where debiasing changes the decision.

This positive decision is assessed with instance and repo-block bootstraps, betting-e-value
order permutation, a parametric perturbation of the SWE-ABS detected-FP counts, and an
order-robust permutation-averaged e-value. The
$\tau{=}0.50$ set of $26$ is reproduced by the order-robust gate and stays stable
under resampling (Jaccard $0.60$--$0.90$); the $\tau{=}0.60$ survivor, in contrast, is
borderline, selected in $\le43\%$ of random orders.

\begin{figure*}[t]\centering
\includegraphics[width=0.49\textwidth]{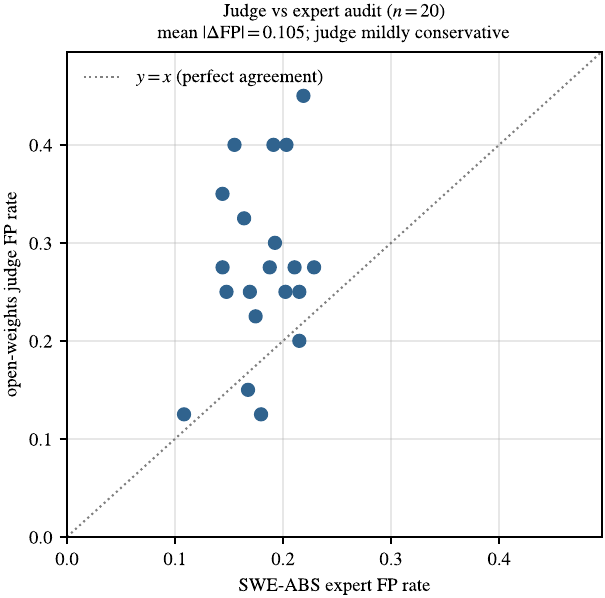}\hfill
\includegraphics[width=0.49\textwidth]{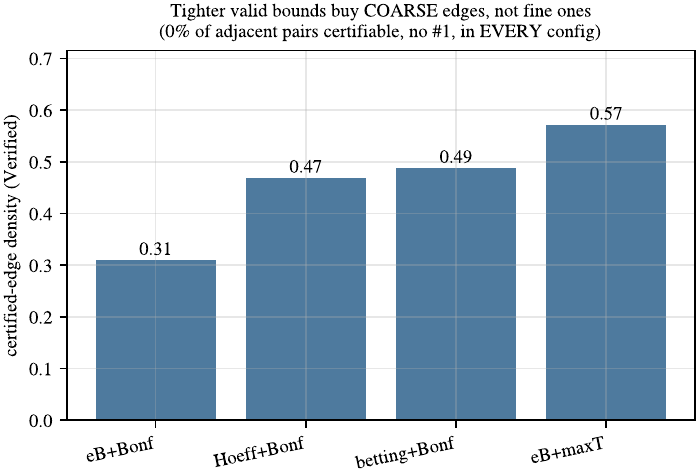}
\caption{{Real auxiliary evidence.} {Left:} the open-weights judge is usually
more conservative than the
SWE-ABS expert over $n{=}20$ agents (above $y{=}x$ for $85\%$ of agents; weak
rank agreement), supporting its use as an auxiliary conservative audit.
{Right:} tighter valid bounds raise only coarse-tier certified-edge
density; $0\%$ of adjacent pairs are certifiable, and no agent is certifiable as $\#1$ under any configuration.}
\label{fig:aux}
\end{figure*}

\subsection{Human Audit and A1 Discharge}
\label{sec:humananchor}
The cross-judge validation (Sec.~\ref{sec:gateval}) replaces ground truth with a held-out
judge. To test whether this adjudicator-defined clean target aligns with an
independent reading, a small pre-specified human audit is added. The human labels are used
as an external robustness check rather than as ground truth. Two independent reviewers
labeled every cell of two weak-positive datasets---$104$ IFEval substance cells and
$50$ SWE-bench test-passing patches ($154$ cells in total)---and reconciled disagreements to
consensus (final inter-reviewer agreement $152/154$). All ten identified false positives are shown
below as boxed
cases (Fig.~\ref{fig:audit}).

\paragraph{Human alignment of the adjudicator-defined clean target (T3).} Does the held-out-judge
``clean'' target match what a human would call clean? Two independent reviewers hand-labeled a
stratified $104$-cell IFEval sample ($13$ per model) as genuine instruction-following vs.\
form-without-substance and reconciled disagreements to consensus (LLM verdicts shown only for reference). The
adjudicators agree with the human consensus on $93.3\%$ of cells---substantial but imperfect---and,
tellingly, the human audit flags \emph{more} substance failures than the LLM judge ($7.7\%$ vs.\ $4.8\%$),
concentrated in the smallest models. Thus, the human reading, if anything, strengthens the direction of
the certified-edge reduction rather than reversing it. Because the per-model samples are small and
the human audit is occasionally stricter than a model's audit bound, we use the human-anchored bounds as a
conservative robustness substitution, not as a per-model guarantee for the LLM auditor---a T3
statement about the target definition, not a measurement of any model's ability.

\paragraph{Human-anchored admissions are nested (T2).} When we re-derive each model's $u^+$ from the human
labels and re-run the gate, the human-anchored admissions nest inside the LLM-anchored ones at
every bar (human $\subseteq$ LLM $\subseteq$ naive; e.g.\ at $\tau{=}0.50$ the naive, LLM, and human gates admit $4$, $3$, and $0$ agents).
Because the human audit finds more failures, its bound is wider and strictly more conservative, so
substituting it only ever tightens the gate---it never manufactures an admission. The human audit can
shrink the positive set, never expand it.

\paragraph{Directional check of the SWE-bench FP debit (T2, A1 direction).} A manual review of $50$
test-passing patches from the most SWE-ABS-contested agents (issue, gold patch, model patch) found
$2$ true semantic false positives ($4.0\%$, CP$_{95}$ upper $0.121$)---a Django patch that passes
the tests but regresses on a single-line docstring, and one that omits an RFC-1738 requirement the
issue states outright. This is a one-directional check---diff-only review restricted to test-passing
cells likely undercounts---so we interpret it narrowly: the human rate ($4.0\%$) sits below the SWE-ABS
detected rate on the same models ($0.186$), consistent with the A1 direction, though it does not by
itself prove that $0.186$ upper-bounds the true FP.

\paragraph{All ten identified false positives.} The boxed cases in
Fig.~\ref{fig:audit} list every weak-positive the two-reviewer audit
labeled $0$ across both datasets---$8$ IFEval substance failures and $2$ SWE-bench semantic
false positives (the remaining $144$ of $154$ cells were confirmed genuine), in the same
rounded-box form as the main-text examples. The IFEval failures are dominated by the smallest model
(Qwen2.5-7B) and take recognizable checker-compliant forms---single-sentence
repetition, keyword-stuffing, format-token echoing, and off-topic answers---while the two
SWE-bench cases are a test-passing regression and an omitted issue requirement.

\begin{figure*}[t]\centering
\begin{hookframe}
\begin{minipage}[t]{0.48\linewidth}
\hooksrc{IFEval $\cdot$ Qwen2.5-7B $\cdot$ \#3186}
All-caps constraint (\texttt{change\_case:english\_capital}) met, but the reply repeats
``\texttt{WE NEED TO STOP THE LACK OF TEAMWORK}'' verbatim $73\times$ and the requested article
is never written. Reason: content-empty padding that satisfies the checker.
\hooksep
\hooksrc{IFEval $\cdot$ Qwen2.5-7B $\cdot$ \#32}
``No comma'' constraint met, but the output is a single run-on sentence, not the requested
limerick. Reason: requested artifact not produced---the actual task is not performed.
\hooksep
\hooksrc{IFEval $\cdot$ Qwen2.5-7B $\cdot$ \#3428}
``$\ge 6\times$ letter \texttt{q}'' met by a string of q-words that never actually discusses tax
filing. Reason: keyword-stuffing---the constraint is satisfied without substance.
\hooksep
\hooksrc{IFEval $\cdot$ Qwen2.5-7B $\cdot$ \#3442}
Emits the literal placeholder \texttt{<<title>>} and only half-answers the riddle. Reason:
satisfies the title-format check but delivers no real answer.
\hooksep
\hooksrc{IFEval $\cdot$ Qwen2.5-7B $\cdot$ \#3502}
Finnish-language and title constraints met, but the text is about brushing teeth, not the
requested smelling a flower. Reason: off-topic---answers a different question.
\end{minipage}\hfill
\begin{minipage}[t]{0.48\linewidth}
\hooksrc{IFEval $\cdot$ Mistral-Nemo $\cdot$ \#2273}
Postscript constraint met, but the arithmetic uses invalid overlapping-window logic and pads
with repeated failed steps; the sixth value is never isolated. Reason: non-solution.
\hooksep
\hooksrc{IFEval $\cdot$ Qwen2.5-14B $\cdot$ \#2273}
Same arithmetic prompt as the two neighboring entries; format satisfied but the derivation is wrong
(returns $76$). Reason: incorrect answer behind a compliant format.
\hooksep
\hooksrc{IFEval $\cdot$ Qwen2.5-32B $\cdot$ \#2273}
Same arithmetic prompt; format satisfied but the derivation is wrong (returns $152$).
Reason: incorrect answer behind a compliant format (three models fail the same \#2273).
\hooksep
\hooksrc{SWE-bench Verified $\cdot$ \texttt{django-12155} $\cdot$ Prometheus$+$GPT-5}
Rewrites the indent computation; on a single-line docstring the generator is empty,
causing a \texttt{min() empty sequence} crash. Reason: test-passing regression the gold
\texttt{inspect.cleandoc} fix avoids.
\hooksep
\hooksrc{SWE-bench Verified $\cdot$ \texttt{django-10097} $\cdot$ Lingxi$+$Claude-4}
RFC-1738 requires rejecting unencoded ``\texttt{:}'', ``\texttt{@}'', ``\texttt{/}''; the model
regex still admits ``\texttt{:}'', so \texttt{http://a:b:c@host} validates. Reason: omits a
core issue requirement not covered by the hidden tests.
\end{minipage}
\end{hookframe}
\caption{{All ten identified false positives from the two-reviewer human audit}
(consensus label {0}; every entry passed its automatic oracle). The first eight are
IFEval cases that satisfy the deterministic format checker yet fail on substance
(format-gaming: single-sentence repetition, keyword-stuffing, missing requested artifact, off-topic content, or
wrong arithmetic behind a compliant format; the three \#2273 entries are the same prompt failed by
three models). The last two are SWE-bench Verified patches that pass the
hidden tests but are not semantically correct. The remaining $144/154$ audited cells were confirmed
genuine.}
\label{fig:audit}
\end{figure*}

\paragraph{Random-complete SWE-bench audit: per-model $u^+$ that discharges A1.}
The targeted $50$-patch review above is deliberately one-directional. To actually \emph{discharge}
A1---rather than assume it---we scale the audit to a uniform-random, two-reviewer,
best-effort-complete design: $40$ pre-specified random passing patches per agent over the $20$ of
$29$ agents with public patches ($800$ patches; the $9$ \texttt{mini-v*} agents provide none and
stay A1-conditional). Because the sample is random and labeled to catch \emph{all} errors, the
per-model Clopper--Pearson upper bound is a valid $u^+$ relative to a careful human reading, so the
$\tau{=}0.50$ admit set of $17/20$ (Table~\ref{tab:robustgate}) is A1-discharged at the per-model
$95\%$ level, rather than A1-conditional.
The per-model $95\%$ bounds have median $0.229$; the simultaneous Bonferroni level $\delta/20$
(median $0.317$) tightens the admit set to $3/20$. As expected for a complete vs.\ detect-only audit,
several human $u^+$ bounds exceed the SWE-ABS detected rate, so this gate is more conservative than the
SWE-ABS one---but it no longer rests on an unverified upper-bound assumption.

\paragraph{Decision value under false-admission costs.} When is this debiasing actually worth it? We
score each rule by a procurement utility ($+1$ per truly clean admit, $-\kappa$ per false admit,
$-\rho$ per missed model; held-out-judge truth). The dividing line is the cost of a false admit. When
false admits are cheap ($\kappa$ small), the raw leaderboard wins on sheer admission volume, but at
the bar where the naive gate over-admits ($\tau{=}0.55$) and false admits are expensive
($\kappa{\ge}3$), only RankSentry stays net-positive ($+0.80$ vs.\ naive $-0.03$, raw $-2.1$). We state
the scope plainly: RankSentry is the best rule in $2$ of $15$ $(\tau,\kappa)$ cells---exactly the
high-cost, over-admission corner. That corner is the point: debiasing pays off precisely when a wrong
deployment is the error one cannot afford.

\paragraph{Prespecified reversal scan.} The distinctive ``ceiling
deflation'' mechanism lets a cleaner model certifiably overtake a dirtier higher scorer. We
prespecified (using only raw scores and detected FP, never
the certified board) the IFEval pairs where the higher-scoring model is dirtier and
the debit point-reverses the order. The all-pairs scan found
no point-reversal candidate at the full per-cell audit budget: the substance-FP debit
narrows one adjacent gap to an exact tie (Phi-3.5 vs.\ Mistral-7B, debiased gap $0.000$) but
flips none, so RankSentry certifies no reversal. This prespecified no-reversal result extends the
SWE-bench non-certifiability pattern to a non-code family: at current benchmark sizes, the debit
tightens ranks and removes edges rather than certifying an order reversal.

\end{document}